\documentclass[11pt,letterpaper]{article}
\usepackage[english]{babel}
\usepackage[OT1]{fontenc}
\usepackage[margin=1in]{geometry}
\usepackage{titling}
\usepackage{graphicx}
\usepackage{amsthm,amssymb}
\usepackage[cmex10]{amsmath}
\usepackage{bm,mathtools,bbm}
\usepackage{booktabs,array}
\usepackage{algorithm,algpseudocode}
\usepackage{caption,float,placeins,needspace}
\usepackage[multiple]{footmisc}
\usepackage[round,authoryear]{natbib}
\usepackage[colorlinks=true,linkcolor=blue,citecolor=blue,urlcolor=black]{hyperref}
\hypersetup{
    pdftitle={Sequential Learning for Adaptive Network Formation with Unobserved Heterogeneity},
    pdfkeywords={Adaptive network formation, unobserved heterogeneity,
        complementarities, batched structured bandits,
        weighted stochastic block models, LLM agents}
}
\hypersetup{pdfauthor={Yan Xu and Bo Zhou}}

\numberwithin{equation}{section}
\algrenewcommand\algorithmicrequire{\textbf{Input:}}
\algrenewcommand\algorithmicensure{\textbf{Output:}}
\bibpunct[, ]{(}{)}{,}{a}{}{,}

\def\BIBand{and}

\newtheorem{assumption}{Assumption}

\newtheorem{proposition}{Proposition}
\newtheorem{corollary}{Corollary}

\newtheorem{lemma}{Lemma}[section]
\newtheorem{remark}{Remark}[section]

\newcommand{\defeq}{\equiv}
\newcommand{\trans}{\top}
\newcommand{\indicator}{\mathbbm{1}}
\newcommand{\dd}{\mathrm{d}}
\newcommand{\mfzero}{\mathbf{0}}
\newcommand{\SR}{\mathbb{R}}
\newcommand{\wto}{\Rightarrow}
\newcommand{\op}{o_{\mathrm{P}}}
\newcommand{\filtr}{\mathcal{F}}
\newcommand{\Exp}{\mathbb{E}}
\newcommand{\policy}{\psi}

\newcommand{\p}{p}
\newcommand{\q}{q}
\newcommand{\vq}{\boldsymbol{\q}}
\newcommand{\pint}{\theta}
\newcommand{\pintb}{\boldsymbol{\pint}}
\newcommand{\lpint}{h}
\newcommand{\lpintb}{\boldsymbol{\lpint}}
\newcommand{\pz}{\pi}
\newcommand{\pzb}{\boldsymbol{\pz}}
\newcommand{\n}{n}
\newcommand{\m}{m}
\newcommand{\Z}{Z}
\newcommand{\vZ}{\boldsymbol{\Z}}
\newcommand{\Zjl}{Z_{i_1(j)}}
\newcommand{\Zjr}{Z_{i_2(j)}}
\newcommand{\score}{\dot{\ell}}
\newcommand{\CS}{\Delta}
\newcommand{\CSb}{\boldsymbol{\CS}}
\newcommand{\QV}{\mathcal{Q}}
\newcommand{\FI}{\mathcal{I}}
\newcommand{\bound}{d}
\newcommand{\x}{x}

\newcommand{\SZ}{\mathcal{Z}}
\newcommand{\lvl}{\mu}
\newcommand{\lvlb}{\boldsymbol{\lvl}}
\newcommand{\logistic}{\Lambda}
\newcommand{\cesmean}{\lvl^{\mathrm{CES}}}
\newcommand{\cesp}{\gamma}
\newcommand{\cespb}{\boldsymbol{\cesp}}

\title{Sequential Learning for Adaptive Network Formation with Unobserved Heterogeneity}

\author{
    Yan Xu\thanks{Assistant Professor, Department of Marketing, Virginia Tech. E-mail:
    \protect\href{mailto:yanx19@vt.edu}{yanx19@vt.edu}.}
    ~and
    Bo Zhou\thanks{Assistant Professor, Department of Economics, Virginia Tech. E-mail:
    \protect\href{mailto:bzhou@vt.edu}{bzhou@vt.edu}.}
}

\date{}

\let\origabstract\abstract
\renewcommand{\abstract}{\setlength{\leftmargini}{0pt}\origabstract\normalsize}

\begin{document}
\maketitle

\vspace{-3.3em}
\begin{abstract}
\noindent
Firms and platforms repeatedly decide who interacts with whom to improve
collaboration, learning, and social outcomes. Often, they observe interaction
outcomes but not individual characteristics or how these combine. Outcomes are
observed only for chosen interactions, creating an exploration--exploitation
trade-off. To meet these challenges, we develop Sequential Bayesian Assignment
(SBA), a batched structured-bandit algorithm that jointly learns individual
heterogeneity and the production relationship to guide network formation. It
combines approximate Bayesian updating with a network production model: a
parametric constant-elasticity-of-substitution model or a flexible weighted
stochastic block model with latent types. SBA incorporates reference-batch
updating to stabilize estimation as assignments concentrate, and Bayesian
model averaging to accommodate an unknown number of types. Because assignments
depend on earlier outcomes, standard asymptotic arguments need not apply.
Under regularity conditions, we derive a sequential Gaussian representation of
learning.
It shows that SBA can learn the production relationship one batch at
a time with no asymptotic loss of information.
We evaluate SBA in Monte Carlo simulations and in LLM-agent
environments, where outcomes arise from dialogue and the data-generating
process is unknown. In both settings, SBA substantially reduces regret within
a few batches and outperforms explore-then-commit policies, an unstructured
bandit, and heuristic rules.

\vspace{6pt}
\noindent \textbf{Keywords:} Adaptive network formation, unobserved heterogeneity,
complementarities,\\
batched structured bandits, weighted stochastic block models, LLM agents.
\end{abstract}

\section{Introduction} \label{sec:introduction}

Interactions among individuals are central to economic, organizational, and
social activity. Firms and platforms decide who interacts with whom: managers
form work teams, educational platforms match students for peer tutoring, and
social platforms
connect users.\footnote{%
\href{https://knowledge.kantata.com/hc/en-us/articles/360054877814}{Kantata's
Team Builder} recommends employees for a project's open roles; in a classroom
study,
\href{https://assets.peerteach.org/peerteach.org/s/Technology-Mediated-Peer-Learning-Environments.pdf}{PeerTeach}
re-pairs tutoring partners weekly by topic mastery; and
\href{https://www.help.tinder.com/hc/en-us/articles/45177402513549-Speed-Date}{Tinder's
Speed Date} arranges consecutive three-minute video conversations.} These
interactions form a network, with individuals as nodes, pairwise interactions
as links, and expected outcomes as link weights. Each outcome---team output, a
learning gain, or the formation of a social tie---depends on both
participants' characteristics and on how those characteristics
combine to produce it.\footnote{%
This dependence is documented for team output in production and sales
\citep{hamilton2003team,chan2014compensation}, among tax collectors and
real estate agents \citep{weigel2024supermodular,xu2024heterogeneous}, for
learning gains among coworkers and paired students
\citep{chan2014learning,fafchamps2018peer}, and for
tie formation in online dating \citep{hitsch2010matching}.} What each
individual contributes, however, is often unobserved; only the joint outcome
is observed. A planner---a firm, manager, or platform---who chooses which
pairs interact and how often to maximize expected total outcomes must
therefore learn both the characteristics and how they combine from joint
outcomes alone. What the planner learns from earlier interactions can improve
later assignments, but it observes outcomes only for the pairs it forms. It
therefore faces an exploration--exploitation trade-off: choosing pairs with
high predicted outcomes favors current performance, while other pairings may
provide information that improves future assignments. This trade-off calls for
an adaptive policy, one that learns as it assigns.

In this paper, we develop Sequential Bayesian Assignment (SBA), a batched
structured-bandit algorithm that jointly learns individual heterogeneity and
the production relationship to guide network formation. SBA combines a network
production model with approximate Bayesian updating. The model links
expected outcomes through shared individual characteristics and production
parameters, so the outcomes of formed pairs inform predictions for pairs not yet
formed, and these predictions determine the next batch of assignments.
After each batch, SBA updates its beliefs sequentially from the new outcomes
instead of refitting the model to the full history. We support this design
with an asymptotic theory of learning under adaptive assignment. Each assignment depends on
earlier outcomes, so standard asymptotic arguments need not apply. Our theory accounts for this dependence
and shows that, asymptotically, sequential updating
captures, via a sufficient statistic, all the information the
observed outcomes carry about the production parameters.

We consider two specifications of the network production model with latent
individual characteristics: one imposes a parametric form on how these
characteristics combine to produce outcomes, and the other estimates this
relationship flexibly. The parametric specification is the
constant-elasticity-of-substitution (CES) model, which represents each
individual by a continuous fixed effect and allows different degrees of
substitutability between participants' inputs, while maintaining a
partner-independent ranking of individuals
\citep[e.g.,][]{ahmadpoor2019decoding,bonhomme2024neyman}. The
flexible specification is the weighted stochastic block model (WSBM), which
assigns individuals to latent types and leaves expected outcomes unrestricted
across type pairs \citep{bonhomme2021teams,jochmans2024nonparametric,xu2024heterogeneous}. It therefore allows partner-dependent
rankings: two types may perform well together even when pairs within either
type perform poorly. Incorporating either into a bandit algorithm is
nontrivial: CES is nonlinear and WSBM has latent
types, so neither generally admits a closed-form posterior, and each
requires tractable sequential inference for both
individual characteristics and production parameters.

Methodologically, SBA is, to our knowledge, the first bandit algorithm for
pairing individuals that learns both their latent characteristics and the
production relationship through which those characteristics combine. Existing
approaches each forgo part of this design. Matching bandits assume a known
production rule or observed types; the weakest-link and strongest-link rules
of \citet{johari2018exploration}, for example, are limiting cases of our
parametric CES specification. Explore-then-commit policies estimate the model once
and then fix the assignment. Unstructured
bandits learn each pair's expected outcome separately, and heuristic rules,
such as pairing individuals with similar past outcomes
\citep[e.g.,][]{hamilton2003team}, employ no production model. SBA's design
also has two practical advantages. First, it does not require data on
individual characteristics, which matters where privacy regulation limits
the use of personal data. Second, it does not require a known production rule, and its
flexible specification imposes no functional form on the production
relationship, since any such form is difficult to justify a priori for interactions between
people. We benchmark SBA against explore-then-commit policies, an
unstructured bandit, and heuristic rules, and show that it outperforms all
three under the flexible specification.

Theoretically, we provide an asymptotic foundation for learning a network
production model under adaptive assignment, where batches are not independent
samples from a fixed design because each assignment depends on earlier
outcomes. Existing inference results under adaptive sampling concern treatment
effects or regression coefficients
\citep{zhang2020inference,kasy2021adaptive}; here the unknowns are individual
characteristics and production parameters recovered from joint outcomes.
Under identification and regularity conditions, we establish a batched form of
local asymptotic normality and derive a sequential Gaussian limit experiment. By
the representation theorem of \citet{hirano2023asymptotic}, this limit
experiment represents learning under adaptive assignment. The within-batch
step follows from standard likelihood theory for CES and from
\citet{zhouxu2026variational} for WSBM, who show that, with a fixed
number of types, variational estimates behave asymptotically as if types were
observed. The limit experiment
guides how SBA learns. In this experiment, each batch supplies a Gaussian signal
whose precision is determined by that batch's assignments, and the accumulated
signals and precisions form a sufficient statistic. SBA therefore fits the model to
each batch on its own and adds the result to its beliefs, retaining the full
information in the history without revisiting earlier outcomes. The limit
experiment also shows that SBA's assignments lose little: regret per interaction in
the next batch
vanishes as the batch size grows, even though
assignments adapt to earlier outcomes.

We extend SBA to address two practical difficulties. First, as assignments
concentrate on pairs with high predicted outcomes, later batches offer limited
variation, and estimation from such a batch alone becomes numerically
unstable. We introduce sequential reference-batch updating, which uses the
initial exploratory batch to stabilize estimation in later batches and adjusts
the belief update so that its information is not counted twice. Second, the
number of latent types in WSBM is rarely known when assignment begins, and
beliefs formed under one number of types do not carry over to another. We
therefore adapt Bayesian model averaging (BMA)
\citep{hoeting1999bayesian,raftery2010online} to sequential updating,
weighting candidate numbers of types by their log predictive scores on each new batch.

We evaluate SBA in two complementary environments. In Monte Carlo
simulations, the data-generating process (DGP) is known, so each specification
can be made correct or misspecified by design. We apply both specifications to
CES and WSBM processes, and then add two complications: an unknown number of
types, and turnover, in which individuals enter and exit between batches as
employees and platform users do. In environments populated by large language
model (LLM) agents, the DGP is unknown, as it is to a planner in practice, so
no specification is known to be correct. Agents conditioned on survey-based
personas from Twin-2K-500 \citep{toubia2025twin} negotiate a joint ranking of
priorities or play a prisoner's dilemma, and outcomes arise from their
dialogue and decisions.
Three findings hold in both environments. First, adaptive learning outperforms
the benchmarks. Under either specification, SBA incurs lower regret than
explore-then-commit and the unstructured bandit; with the flexible
specification, it also incurs lower regret than every heuristic rule we
consider. Second, the flexible specification is more robust to
misspecification: it forgoes little where the parametric specification
performs better and gains substantially where it does not. Third, BMA achieves
lower average regret than any fixed number of latent types we tested, so the planner need
not commit to one before assignment begins. Finally, in the simulations with
turnover, SBA retains most of its gains. Its advantage over one-batch
explore-then-commit in the final batch grows with the turnover rate.

This paper contributes to research on heterogeneity and complementarities in
interactions between individuals. \citet{bonhomme2021teams} provides an
econometric framework for estimating how individuals' characteristics combine
in team production, and \citet{bhattacharya2009inferring} and
\citet{graham2014complementarity} develop methods to infer how reallocating
individuals changes aggregate output. In marketing,
\citet{yildirim2020social} characterize how a firm or platform should design
a consumer community, that is, who is connected to whom, to maximize members'
total effort when their characteristics are known. Empirical studies document such
heterogeneity and complementarities among scientists and inventors
\citep{ahmadpoor2019decoding}, salespeople \citep{chan2014compensation,chan2014learning}, tax
collectors \citep{weigel2024supermodular}, and real estate agents
\citep{xu2024heterogeneous}. This literature separates exploration from
exploitation (as in an explore-then-commit policy).
Heterogeneity and complementarities are estimated once, from
data collected under a given assignment.
Building on its models, we instead develop an adaptive bandit
algorithm that balances exploration and exploitation.

Conversely, as a bandit algorithm, SBA contributes to the literature on sequential learning for
managerial decisions, with applications to website morphing
\citep{hauser2009website}, advertising allocation
\citep{schwartz2017customer}, cold-start allocation of platform traffic to new
advertisers \citep{ye2023cold}, and dynamic pricing \citep{misra2019dynamic}.
Within this literature, our problem is closest to matching bandits, in which
the decision is whom to match with whom rather than which design,
advertisement, or price to offer. \citet{kasy2023matching} learn outcome
relationships across observed types in a semi-bandit framework, whereas
\citet{johari2018exploration}, \citet{johari2021matching}, and
\citet{eichhorn2022online} learn individuals' unknown types under a known
payoff matrix or production rule. Each of these learns one of the two and
takes the other as known. We learn both from pair outcomes alone: every
outcome updates beliefs about two individuals and about the relationship that
combines their characteristics.
Lastly, an emerging literature uses LLM agents to simulate human participants
\citep[e.g.,][]{horton2023large,toubia2025twin}. We use them instead as a
testbed for adaptive algorithms. Because we observe outcomes for every
candidate pair, we can measure regret without specifying the data-generating
process.

The rest of the paper is organized as follows. Section~\ref{sec:model}
presents the network production model and formulates sequential assignment as
a batched structured bandit. Section~\ref{sec:algorithm} develops SBA and its
asymptotic foundations, and Section~\ref{sec:extensions} introduces
reference-batch updating and BMA. Sections~\ref{sec:numerical}
and~\ref{sec:ai_agents} report the Monte Carlo simulations and the LLM-agent
evaluation, and Section~\ref{sec:conclusion} concludes.
Appendix~\ref{app:asymptotic_representation} states the assumptions and
gives the proofs of the asymptotic results.
Appendix~\ref{app:llm_design} describes the design of the LLM-agent
experiments, and Appendix~\ref{app:benchmarks} defines the benchmark policies.

\section{Network Formation: Model and Decision Problem} \label{sec:model}

Section~\ref{sec:pairing} introduces the network production model and the
oracle assignment problem; Section~\ref{subsec:timing} formulates sequential
assignment as a batched structured bandit, specifying feedback, policies, and
regret; and Section~\ref{subsec:models} presents the parametric (CES) and
flexible (WSBM) specifications.

\subsection{\texorpdfstring{Network Production and Oracle Assignment}{Network Production and Oracle Assignment}}\label{sec:pairing}\label{subsec:setup}

We consider a planner who repeatedly forms pairs from a common pool of
individuals.
Assignments are
made in batches, such as a month of work assignments or a week of paired
practice sessions on an online learning platform.
We take batch size and timing as given by the application's planning
cycle (see \citealp{perchet2016batched} on choosing batch boundaries).
The planner chooses all assignments in a batch before observing any of their outcomes,
although the interactions need not occur at the same time.
The assignments in a batch form a network, with
individuals as nodes and interactions as links; repeated interactions between
the same pair are multiple links.
The planner observes outcomes only for the interactions it assigns, and after
each batch it uses them to update its beliefs and plan the next batch's
network.
Its objective is to maximize expected total outcomes over time.

\subsubsection*{\texorpdfstring{The Network Production Model}{The Network Production Model}}

The pool consists of $\n$ individuals.
Each individual $i$ has a latent characteristic $\Z_i\in\SZ$, which may summarize
skills, working styles, or preferences that the planner rarely observes directly.
The network production model specifies how the characteristics of two paired individuals jointly determine the distribution of their interaction
outcome.
In each batch, the planner forms $\m$ interactions.
Interaction $j$ pairs two distinct individuals $i_1(j)$ and $i_2(j)$ and yields
outcome $Y_j$.
An individual may participate in multiple interactions within a batch.
We treat the tasks underlying interactions as homogeneous\footnote{For
an analysis of matching individuals to
heterogeneous tasks, see \citet{johari2021matching}.}
and, for
exposition, take the pool as fixed across
batches; Section~\ref{subsec:simulation_turnover} allows individuals to enter and exit between batches.

Let $\mathcal{A}=(e_1,\dots,e_\m)$ denote the assignments in a batch, where
$e_j=(i_1(j),i_2(j))$ is the ordered pair assigned to interaction $j$.
The ordering records the individuals' roles when these differ, and the same
ordered pair may appear more than once.
Conditional on $\mathcal{A}$ and the latent characteristics
$\vZ=(\Z_1,\dots,\Z_\n)^\trans$, outcomes are independent across
interactions, with
\begin{align} \label{eqn:model_pairwise}
Y_j \,|\, \mathcal{A},\Zjl=z,\Zjr=z'
    \sim \p_{\pint(z,z')}, \qquad z,z'\in\SZ.
\end{align}
The outcome parameter $\pint(z,z')\in\SR$ indexes this distribution.
The corresponding expected pair outcome, or pair mean, is
\begin{equation} \label{eqn:lvl_def}
\lvl(z,z')
    \defeq \Exp\!\left[Y_j\,|\,\mathcal{A},\Zjl=z,\Zjr=z'\right]
    =\int y\,\p_{\pint(z,z')}(y)\,\dd y.
\end{equation}
For discrete outcomes, $p$ is a probability mass function and the integral
becomes a sum.
Suppressing $(z,z')$, examples of outcome distributions include
\begin{equation} \label{eqn:outcome_families}
\p_{\pint}=
\left\{
\begin{array}{@{}lll@{}}
    \mathrm{N}(\lvl,\sigma^2),
    & \lvl=\pint,
    & \text{continuous outcome},\\[3pt]
    \operatorname{Bernoulli}\!\left(\lvl\right),
    & \lvl=\logistic(\pint),
    & \text{binary outcome},\\[3pt]
    \operatorname{Poisson}\!\left(\lvl\right),
    & \lvl=\exp(\pint),
    & \text{count outcome},
\end{array}
\right.
\end{equation}
where $\sigma^2$ is the variance for Gaussian outcomes and
$\logistic(u)=e^u/(1+e^u)$ is the logistic function.
In each case, only the pair mean enters the assignment problem in
Equation~\eqref{eqn:pairing_program}; the distribution itself is estimated through its outcome parameter $\pint$ (Section~\ref{sec:algorithm}).

\begin{remark}[Interchangeable roles]\label{rem:interchangeable_roles}
When the two roles in an interaction are interchangeable, we impose
$\pint(z,z')=\pint(z',z)$, which implies $\lvl(z,z')=\lvl(z',z)$; the individuals' characteristics may still differ.
If the assignment constraints also treat the roles identically, a pair can be represented as the unordered set $\{i,i'\}$.
Symmetry is
imposed by setting the role weight \(\alpha=1/2\) for CES and
\(\theta_{ab}=\theta_{ba}\) for WSBM
(Section~\ref{subsec:models}).
Our numerical analyses use these symmetric specifications.
\end{remark}

\subsubsection*{\texorpdfstring{The Oracle Assignment Problem}{The Oracle Assignment Problem}}

We first consider a fully informed planner who knows every individual's latent
characteristics and each pair's expected outcome.
This planner maximizes the expected total outcome within a batch, subject to the
assignment constraints specified below.
We refer to this planner as the oracle.

Let $\mathcal{E}$ denote the set of candidate pairs.
When roles differ, $\mathcal{E}=\{(i,i'):i\neq i'\}$ contains both orientations
of each pair.
When roles are
interchangeable (Remark~\ref{rem:interchangeable_roles}),
$\mathcal{E}=\{\{i,i'\}:i\neq i'\}$ contains each unordered pair once, and each $e_j$ in $\mathcal{A}$ is read as unordered,
so that $(i,i')$ and $(i',i)$ count as the same pair.
A
pair $e$ of individuals $i$ and $i'$ has true expected outcome
$\lvl_e=\lvl(\Z_i,\Z_{i'})$.
Let
$\x_e=\sum_{j=1}^{\m}\indicator\{e_j=e\}$ denote the number of interactions
assigned to pair $e$.
The count vector $\boldsymbol{x}=(\x_e)_{e\in\mathcal{E}}$ specifies which pairs
interact and how often.
Since each interaction assigned to pair $e$ has expected outcome $\lvl_e$, the
pair contributes $\x_e\lvl_e$ to the network's expected total outcome.
The oracle chooses this vector to maximize that outcome:
\begin{equation} \label{eqn:pairing_program}
\max_{\{\x_e\}_{e\in\mathcal{E}}}\quad
    \sum_{e\in\mathcal{E}}\x_e\lvl_e
\end{equation}
subject to $\x_e\in\{0,1,2,\dots\}$ for each $e\in\mathcal{E}$ and
$\sum_{e\in\mathcal{E}}\x_e=\m$.

Depending on the application, the planner may also impose either
or both of two assignment constraints, for example to distribute
workload fairly across employees or to limit repeated practice sessions for the
same pair of learners:
\begin{subequations} \label{eqn:pairing_constraints}
\begin{align}
&
    \bound_i^{\,L}
    \leq
    \sum_{e\in\mathcal{E}(i)}\x_e
    \leq \bound_i^{\,U},
    \qquad i=1,\dots,\n,
        \label{eqn:pairing_workload}\\
&
    \x_e\leq\bar r,
    \qquad e\in\mathcal{E},
        \label{eqn:pairing_repetition}
\end{align}
\end{subequations}
where $\mathcal{E}(i)$ is the set of candidate pairs involving individual
$i$ in either role.  Constraint~\eqref{eqn:pairing_workload}, the
participation constraint,
bounds each individual's number of
interactions in a batch.
This number is the individual's degree in the assignment network, with repeated
interactions counted separately.
The lower bound guarantees a minimum level of assignment, and the upper bound
limits individual capacity.
Constraint~\eqref{eqn:pairing_repetition}, the repeated-pairing
constraint, limits each candidate pair to at most
$\bar r$ interactions per batch.\footnote{The bound is common to all pairs for
simplicity. The assignment problem also accommodates pair-specific upper bounds
$r_e$, which can reflect scheduling restrictions or conflicts of interest known
before assignment. Setting $r_e=0$ excludes a pair from consideration.}
When roles differ, this bound applies separately to the two orientations.
The objective and constraints depend on $\mathcal{A}$ only
through its count vector $\boldsymbol{x}$.
We denote the feasible set of count vectors by $\mathcal{X}$ and an
oracle solution by $\boldsymbol{x}^{\star}\in\mathcal{X}$.

We refer to
Equations~\eqref{eqn:pairing_program}--\eqref{eqn:pairing_constraints} as the
network formation problem; the oracle solves it with the true pair means.
With candidate pairs as links and expected pair outcomes as link weights, it
is a capacitated maximum-weight $b$-matching
problem with a fixed number of interactions.
It can be solved using standard integer linear programming methods.

\subsection{\texorpdfstring{Sequential Assignment as a Batched Structured Bandit}{Sequential Assignment as a Batched Structured Bandit}} \label{subsec:timing}

The oracle assignment problem takes individuals' latent characteristics
and the production relationship, and hence the pair means, as known.
When they are unknown, the planner must learn them from outcomes while
choosing assignments.
We cast this problem as a batched structured bandit, a formulation that applies to any policy; Section~\ref{sec:algorithm} develops the
algorithm.
We first specify the timing of assignments and feedback, then define a
policy and the regret by which it is evaluated.
Assigning in batches matches the applications above, where a period's assignments are planned
in advance, and keeps learning tractable: adaptation enters only from one batch to the
next.
We index batches by $t=0,1,\dots,T$, each containing $\m$ interactions, with
batch~$0$ providing the initial exploratory observations.
At the start of batch $t$, the planner uses only information from
completed batches to choose a feasible network
$\mathcal{A}_t=(e_{1,t},\dots,e_{\m,t})$, where
$e_{j,t}=(i_1(j,t),i_2(j,t))$ is the pair assigned to interaction $j$.

At the end of batch $t$, the planner observes the outcomes
$\mathcal{D}_t=(Y_{1,t},\dots,Y_{\m,t})$, one for each assigned interaction.
Conditional on the individual characteristics $\vZ$, the history of earlier
assignments and outcomes, and the assignments $\mathcal{A}_t$, the outcomes in
batch $t$ are independent and follow Equation~\eqref{eqn:model_pairwise}:
a pair's outcome distribution is the same in every batch and does not depend
on earlier interactions.
The planner's information after batch $t$ is the history
$\mathcal{F}_t=(\mathcal{A}_0,\mathcal{D}_0,\dots,\mathcal{A}_t,\mathcal{D}_t)$.
A \emph{policy} is a sequence of rules $\policy_0,\dots,\policy_T$, where
$\policy_t$ maps the history $\mathcal{F}_{t-1}$ to a network $\mathcal{A}_t$
whose count vector $\boldsymbol{x}_t$ belongs to $\mathcal{X}$.
A rule may also use randomization that is independent of the outcomes, and
$\policy_0$, which has no history to use, is the exploratory design,
which we take as given.

Because outcomes are observed only for assigned pairs, a policy affects
both current production and the information available for future assignments.
In bandit terms, each candidate pair is an arm.
The planner chooses a feasible network, which plays many arms at once, and observes each assigned interaction's outcome, not
only the network's total.
All assignments in a batch are chosen before their outcomes are observed, so the problem is batched.
The production model links pair means through individual characteristics and
common parameters, allowing outcomes of assigned pairs to inform
predictions for unassigned pairs, which makes it
structured.

We evaluate a policy by the expected outcome forgone relative to the
oracle.
Let
$R(\boldsymbol{x})=\sum_{e\in\mathcal{E}}\x_e\lvl_e$ be the expected total
outcome of the network with count vector
$\boldsymbol{x}$.
Batch regret and cumulative regret over the adaptive batches through batch $t$ are
\begin{align} \label{eqn:cumulative_regret}
\mathrm{regret}_t
    &=R(\boldsymbol{x}^{\star})-R(\boldsymbol{x}_t),
    &\mathrm{Regret}_{1:t}
    &=\sum_{u=1}^{t}\mathrm{regret}_u.
\end{align}
Cumulative regret excludes
the exploratory batch~$0$, whose expected cost depends on the exploration
design but not on the subsequent adaptive policy.
The planner seeks to minimize expected cumulative
regret, $\Exp[\mathrm{Regret}_{1:T}]$, which is equivalent to maximizing
expected total outcome over batches $1,\dots,T$.
The expectation is over the outcomes and any randomization in the
assignments, given the individual characteristics and production parameters.

\subsection{Two Specifications of the Network Production Model} \label{subsec:models}

We consider two specifications of the network production model: one parametric and
one flexible, each representative of a common approach to modeling individual
heterogeneity.
The parametric specification uses a constant-elasticity-of-substitution (CES)
function with continuous individual fixed effects and a
substitution parameter $\rho$ and role weights common to all pairs.
Because the expected outcome increases with each individual's fixed effect,
CES implies a common ranking of partners.
The flexible specification uses a weighted stochastic block model (WSBM)
\citep{holland1983stochastic,aicher2015learning}, which groups
individuals into latent types and leaves expected outcomes unrestricted across
type pairs.
No such ordering is imposed: the best
partner can differ across types, and two types that each perform well with
others may perform poorly together.

\subsubsection*{The Constant-Elasticity-of-Substitution (CES) Model}\phantomsection\label{subsec:ces}

Under CES, $\Z_i$ is a continuous individual fixed effect.
We require $\Z_i>0$ so that the CES function is defined for every $\rho$.
For binary outcomes, we additionally require $\Z_i<1$.
Thus,
\begin{align} \label{eqn:ces_typespace}
\SZ =
\begin{cases}
\SR_{++}, & \text{continuous or count outcomes},\\
(0,1), & \text{binary outcomes}.
\end{cases}
\end{align}
We model the expected pair outcome as a weighted power mean of the two
individual fixed effects:
\begin{align} \label{eqn:ces_model}
\cesmean_{\rho,\alpha}(z,z')
    \defeq
\begin{cases}
\left(\alpha z^\rho+(1-\alpha){z'}^\rho\right)^{1/\rho},
    & \rho\neq0,\\[4pt]
z^\alpha {z'}^{1-\alpha}, & \rho=0,
\end{cases}
\end{align}
where $\rho\in\SR$ is a common substitution parameter.
\sloppy
The role weight $\alpha\in(0,1)$, also common to all pairs, assigns weight
$\alpha$ to the first role and $1-\alpha$ to
the second, so exchanging the individuals can change the expected outcome.
The role weights sum to one, giving $\cesmean_{\rho,\alpha}(z,z)=z$ and placing
individual effects on the scale of expected pair outcomes.
Because the CES function is homogeneous of degree one, a common multiplicative
scale can be absorbed into the individual effects without changing predicted
pair outcomes.
\par\fussy

For every $\rho\in\SR$ and $\alpha\in(0,1)$, the CES mean lies between
the two individual fixed effects, so the domains in
Equation~\eqref{eqn:ces_typespace} ensure a positive mean for continuous and count outcomes and a success probability
strictly between zero and one for binary outcomes.
The parameter $\rho$
governs substitutability: the smaller $\rho$ is, the closer the expected outcome
is to the lower of the two fixed effects.
As $\rho\to-\infty$, the model approaches weakest-link production,
$\min(z,z')$, and as $\rho\to+\infty$, strongest-link production,
$\max(z,z')$.
The case $\rho=0$ gives the weighted geometric mean, while $\rho=1$ gives the
additive form $\cesmean_{1,\alpha}(z,z')=\alpha z+(1-\alpha)z'$, which at $\alpha=1/2$ has the same additive form as the two-person
specification in \citet{bonhomme2021teams}, up to a scale normalization.

Under CES, the planner must
learn the $\n$ individual fixed effects $\Z_i$ and the common parameters $\rho$
and $\alpha$ from pair outcomes.
With $\alpha=1/2$ (Remark~\ref{rem:interchangeable_roles}), $\n+1$ unknowns
remain, and we write $\cesmean_\rho=\cesmean_{\rho,1/2}$.
Because
CES specifies the pair mean $\lvl$ directly, the outcome parameter $\pint$ in
Equation~\eqref{eqn:outcome_families} follows from $\lvl$.

\subsubsection*{The Weighted Stochastic Block Model (WSBM)}\phantomsection\label{subsec:wsbm}

Let $\Z_i\in\SZ=\{1,\dots,K\}$ denote individual $i$'s latent type.
Each individual's type is drawn independently from a common distribution and
remains fixed:
\begin{equation}
\Pr(\Z_i=a)=\pz_a.
\label{eqn:wsbm_class_distribution}
\end{equation}
Here $\pz_a\geq0$ is the population share of type $a$, and
$\sum_{a=1}^{K}\pz_a=1$; we write $\pzb=(\pz_1,\dots,\pz_K)$.
We take the number of types $K$ as given here;
Section~\ref{subsec:model_averaging} accounts for uncertainty about $K$ through
Bayesian model averaging.

For a pair of types $a$ and $b$, the outcome parameter and
expected outcome are
\begin{align} \label{eqn:wsbm_parameter}
\pint(a,b)=\pint_{ab}, \qquad
\lvl(a,b)=\lvl_{ab},
\end{align}
where $\lvl_{ab}$ is determined by $\pint_{ab}$ through the outcome
family in Equation \eqref{eqn:outcome_families}.
We call $\pint_{ab}$ the
type-pair parameter: it characterizes the outcome distribution shared by
all pairs of those types.
The
matrix $\pintb=(\pint_{ab})_{a,b=1}^K$ of these parameters is unrestricted, apart from the symmetry
$\pint_{ab}=\pint_{ba}$ when roles are interchangeable, so its $K^2$ entries
($K(K+1)/2$ under symmetry) can represent any pattern of expected outcomes
across type pairs.
This flexibility comes with coarser individual heterogeneity: individuals
of the same type are exchangeable, so WSBM captures heterogeneity through type membership rather than
individual effects.
Under WSBM, the planner must learn both the type memberships $\vZ$ and the matrix $\pintb$ from pair outcomes.

\begin{figure}[!htb]
    \centering
    \includegraphics[width=0.85\linewidth]{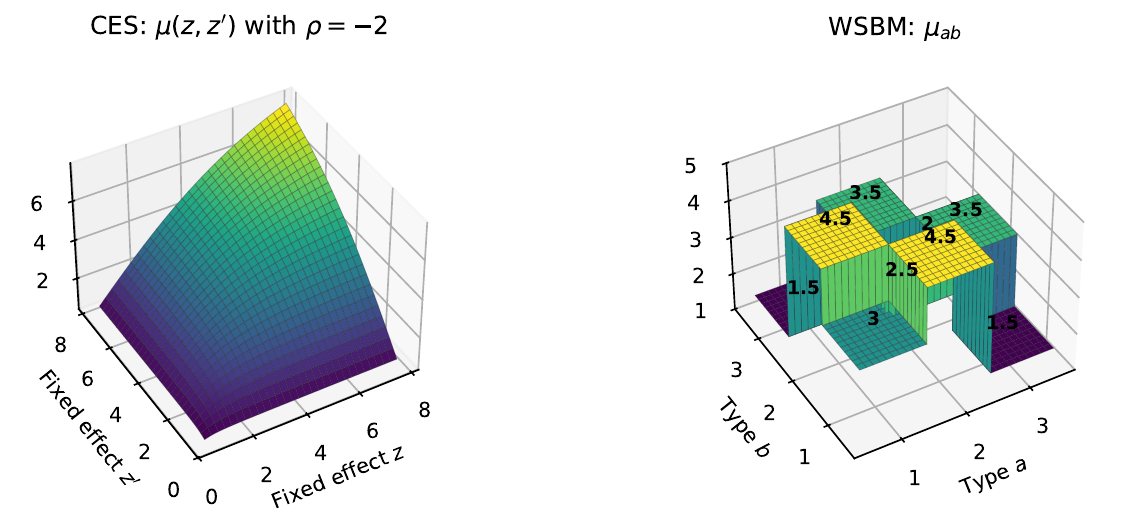}
    \caption{Production surfaces under CES and WSBM.
    Left: CES with $\rho=-2$, $\alpha=1/2$, and $\Z_i$ on $[0.5,7.75]$.
    Right: WSBM with three latent types and  shares $(0.4,0.3,0.3)$; each block
    is labeled by its expected pair outcome.}
    \label{fig:surfaces}
\end{figure}

To
illustrate the production surfaces each specification can represent,
Figure~\ref{fig:surfaces} plots an example of each for continuous outcomes.
Under CES,
$\cesmean_{\rho,\alpha}(z,z)=z$ and
$\cesmean_{\rho,\alpha}(z,z')\leq\max(z,z')$, so a mixed pair never outperforms
the better of the two corresponding equal-productivity pairs.
The flexible WSBM surface allows a pattern that the parametric CES form cannot represent:
a pair from types 1 and 2 has expected outcome $4.5$, above both same-type
values ($3$ and $2.5$).
Conversely, with few types, WSBM approximates a CES surface
only coarsely,
by grouping individuals with similar $z$.
The two specifications are therefore non-nested.

Under either specification, the planner updates its beliefs about these
unknowns, i.e., the individual characteristics and production parameters,
after each batch and uses them to predict pair means and choose the
next assignments.
Section~\ref{sec:algorithm} develops the algorithm.
The two specifications differ in estimation: the CES likelihood is evaluated directly in the individual fixed effects and common
parameters, whereas the WSBM observed-data likelihood sums over all $K^\n$ configurations
of latent types and is approximated by a variational method.

\begin{remark}[Observed covariates]\label{rem:observed_covariates}
The framework does not require observed individual covariates.
When available, these can be incorporated into the production model, with
corresponding adjustments to estimation and belief updating.
\end{remark}

\begin{remark}[Alternative production models]\label{rem:alternative_production_models}
The production model is a modular component of the framework.
Our algorithm can accommodate
specifications beyond CES and WSBM, provided they supply estimates and
uncertainty measures suitable for sequential belief updating, together with
predicted outcomes for candidate pairs.
The estimation and updating steps must be adapted to the chosen specification;
the assignment step continues to use predicted pair outcomes as weights in
the network formation problem in Equation~\eqref{eqn:pairing_program}.
\end{remark}

\section{Learning for Adaptive Network Formation}\label{sec:algorithm}

This
section develops our algorithm, Sequential Bayesian Assignment (SBA), which
learns from each batch's outcomes and uses what it has learned to form the
next network.
What the planner has learned through batch~$t$ is summarized in a
\emph{belief state} $\mathcal{B}_t$, an approximate posterior over individual
characteristics and production parameters.
The belief state is updated sequentially: $\mathcal{B}_t$ combines
$\mathcal{B}_{t-1}$ with estimates from the outcomes of batch~$t$ alone.
After each batch, the belief state gives a predicted outcome for every
candidate pair, including pairs not previously assigned, and the next network
solves the network formation problem in
Equation~\eqref{eqn:pairing_program} with these predictions in place of the
true pair means.
This defines a policy whose rule $\policy_{t+1}$ maps the
belief state to the next network:
\begin{equation}\label{eqn:belief_policy}
\mathcal{A}_{t+1}=\policy_{t+1}(\mathcal{B}_t),
\qquad t=0,\dots,T-1.
\end{equation}
Batch~$0$ is exploratory: a random or balanced network within
$\mathcal{X}$ provides the variation in partners needed for
identification.
SBA's full-history counterpart, \emph{full-history re-estimation}, refits
the model to all accumulated observations after every batch and constructs
$\mathcal{B}_t$ directly from that fit; the exploratory batch, pair
outcome prediction, and assignment are unchanged.
SBA carries earlier evidence forward through beliefs,
avoiding repeated fits to the entire history.
We show that doing so loses no information about the production parameters
asymptotically (Section~\ref{subsec:statistical_foundations}) and retains
most of the assignment gains of full-history re-estimation in finite samples
(Section~\ref{subsec:simulation_specification}).
Algorithm~\ref{alg:adaptive_pairing} summarizes SBA.
Throughout, we use hats for quantities obtained from model fitting and
tildes for those based on accumulated beliefs.

\begingroup
\makeatletter
\renewcommand\fs@ruled{\def\@fs@cfont{\bfseries}\let\@fs@capt\floatc@ruled
  \def\@fs@pre{\hrule height.8pt depth0pt \kern4pt}%
  \def\@fs@post{\kern5pt\hrule height.8pt depth0pt\relax}%
  \def\@fs@mid{\kern4pt\hrule height.4pt depth0pt\kern5pt}%
  \let\@fs@iftopcapt\iftrue}
\makeatother
\begin{algorithm}[!htbp]
\caption{\texorpdfstring{Sequential Bayesian Assignment for adaptive network formation}{Sequential Bayesian Assignment for adaptive network formation}}
\label{alg:adaptive_pairing}
\small
\begin{algorithmic}[1]
\Require Model specification (CES or WSBM);
initial belief $\mathcal{B}_{-1}$;
candidate pairs $\mathcal{E}$; feasible set $\mathcal{X}$;
number of adaptive batches $T$
\Ensure Networks $\mathcal{A}_0,\dots,\mathcal{A}_T$

\State Choose an exploratory network $\mathcal{A}_0$ within
$\mathcal{X}$ using a random or balanced design
\For{$t=0,1,\dots,T$}
    \State Form $\mathcal{A}_t$ and observe outcomes $\mathcal{D}_t$
    \State \textit{Estimation:} fit the model to batch $t$; obtain
    estimates and uncertainty measures, and under WSBM also membership
    probabilities with aligned labels
    \State \textit{Belief update:} combine these estimates with
    $\mathcal{B}_{t-1}$ to obtain $\mathcal{B}_t$
    \If{$t<T$}
        \State \textit{Pair outcome prediction:} compute the predicted outcome
        $\widetilde{\lvl}_{e,t}$ of each pair
        $e\in\mathcal{E}$ from $\mathcal{B}_t$
        \State \textit{Assignment:} solve
        \eqref{eqn:pairing_program} over $\mathcal{X}$ with weights
        $\widetilde{\lvl}_{e,t}$ to obtain $\mathcal{A}_{t+1}$
    \EndIf
\EndFor
\end{algorithmic}
\end{algorithm}
\endgroup

The statistical challenge is that each network is chosen using earlier
outcomes, so the batches are not independent samples from a fixed design, and
standard asymptotic arguments need not apply, even to full-history
re-estimation \citep{zhang2020inference}.
Within each batch, however, the network is fixed before outcomes are observed.
Building on this property and the asymptotic representation theorem of
\citet{hirano2023asymptotic}, we establish a batched form of local
asymptotic normality and derive a sequential Gaussian limit experiment.

Section~\ref{subsec:cycle_estimation} describes within-batch
estimation, Section~\ref{subsec:statistical_foundations} establishes the
asymptotic results that justify combining batch estimates and bound
assignment regret, and Section~\ref{subsec:bayesian_update} specifies how SBA
updates beliefs and predicts pair outcomes.

\FloatBarrier
\subsection{Within-Batch Estimation and Inference}
\label{subsec:cycle_estimation}

\begingroup
After
each batch~$t$, SBA fits the model to that batch alone, using its network
$\mathcal{A}_t$ and outcomes $\mathcal{D}_t$, to obtain the estimates and
uncertainty measures that enter the belief update.
Although $\mathcal{A}_t$ depends on earlier outcomes, it is chosen before the
outcomes of batch~$t$ are observed.
Given the history, the joint density of the batch-$t$ network and outcomes
factors as
\[
p(\mathcal{A}_t,\mathcal{D}_t\mid\mathcal{F}_{t-1};\vZ,\pintb)
=\Pr(\mathcal{A}_t\mid\mathcal{F}_{t-1})\,
p(\mathcal{D}_t\mid\mathcal{A}_t,\mathcal{F}_{t-1};\vZ,\pintb),
\]
where $\vZ$ collects individual characteristics and $\pintb$ the common
production parameters, which together determine the outcome parameter
$\pint(z,z')$ of every pair: $\pintb=(\rho,\alpha)^\trans$ under CES and
$\pintb=(\pint_{ab})_{a,b=1}^K$ under WSBM.
The first factor is the planner's assignment rule; it depends only on the
preceding history and the planner's randomization, not on $\vZ$ or $\pintb$, so estimation uses
only the second factor, the conditional outcome likelihood:
\[
p(\mathcal{D}_t\mid\mathcal{A}_t,\mathcal{F}_{t-1};\vZ,\pintb)
=\prod_{j=1}^{\m}
p_{\pint(\Z_{i_1(j,t)},\Z_{i_2(j,t)})}(Y_{j,t}).
\]
\par\endgroup

\subsubsection*{CES Estimation}\phantomsection
\label{subsec:ces_estimation}

To obtain estimates on a scale suitable for Gaussian belief updating,
we first express the constrained CES parameters on the real line.
For the individual fixed effects, let
\begin{align} \label{eqn:ces_coordinate}
\eta_i=g(\Z_i)=
\begin{cases}
\log \Z_i, & \text{continuous or count outcomes},\\
\logistic^{-1}(\Z_i), & \text{binary outcomes}.
\end{cases}
\end{align}
Here, $\logistic^{-1}(p)=\log[p/(1-p)]$ is the logit function.
We similarly transform the role weight as $\kappa=\logistic^{-1}(\alpha)$,
while $\rho$ requires no transformation.
We collect the transformed parameters in
$\cespb=(\eta_1,\dots,\eta_\n,\rho,\kappa)^\trans$, omitting $\kappa$ when roles are interchangeable.

We express the CES pair means as functions of $\cespb$, using the
inverse transformations to preserve the model's parameter restrictions.
For interaction $j$ in batch $t$, the expected outcome is
\[
\lvl_{j,t}(\cespb)=\cesmean_{\rho,\logistic(\kappa)}\!\left(
g^{-1}(\eta_{i_1(j,t)}),g^{-1}(\eta_{i_2(j,t)})\right).
\]
We
estimate $\cespb$ by maximizing the conditional log-likelihood obtained by
substituting these means into the outcome densities in
Equation~\eqref{eqn:outcome_families}.\footnote{Up to terms independent
of the parameters, this log-likelihood is
$-\frac{\m}{2}\log\sigma^2-\frac{1}{2\sigma^2}\sum_{j=1}^{\m}
(Y_{j,t}-\lvl_{j,t}(\cespb))^2$ for continuous outcomes,
$\sum_{j=1}^{\m}[Y_{j,t}\log\lvl_{j,t}(\cespb)
+(1-Y_{j,t})\log(1-\lvl_{j,t}(\cespb))]$ for binary outcomes, and
$\sum_{j=1}^{\m}[Y_{j,t}\log\lvl_{j,t}(\cespb)-\lvl_{j,t}(\cespb)]$
for count outcomes.}
For continuous outcomes, maximizing over $\sigma^2$ yields the mean squared
residual, reducing estimation to nonlinear least squares.

To quantify estimation uncertainty, we numerically evaluate the expected
Fisher information for
$\cespb$ at the fitted parameters.
We construct this matrix from finite-difference derivatives of the pair means
$\lvl_{j,t}(\cespb)$, weighted by the inverse conditional outcome variances.
The inverse information matrix provides an approximate covariance matrix for
the estimator, from which we obtain standard errors for belief updating in
Section~\ref{subsec:bayesian_update}.

\subsubsection*{WSBM Estimation}\phantomsection
\label{subsec:wsbm_estimation}

Estimation
under WSBM recovers the type memberships $\vZ$ together with the type-pair
parameters $\pintb$ and type shares $\pzb$ for a given number of types $K$.
Unlike the CES likelihood, the WSBM likelihood is computationally infeasible
to evaluate except for very small pools.
Three features together create the difficulty: types are latent, each
individual's type is shared across all its interactions, and outcomes are
observed only for pairs. The likelihood therefore does not
factor across individuals and must sum over joint membership configurations:
\[
p(\mathcal{D}_t\mid\mathcal{A}_t;\pintb,\pzb)
=
\sum_{\boldsymbol{z}\in\{1,\dots,K\}^{\n}}
p(\mathcal{D}_t,\boldsymbol{z}
\mid\mathcal{A}_t;\pintb,\pzb).
\]
This sum contains $K^\n$ terms, a number that grows exponentially in the number of individuals: approximately $5\times10^{47}$ for $K=3$ and $\n=100$.

We address this computational challenge using variational maximum
likelihood, a standard approach to stochastic block model estimation
\citep{daudin2008mixture,celisse2012consistency}.
It approximates the posterior of type memberships by a mean-field
distribution that treats individuals' types as independent, where $q_i(a)$
is the approximate posterior probability that individual $i$ belongs to
type $a$. It then replaces the log-likelihood with the evidence lower bound
(ELBO), which can be computed in $O(\m K^2+\n K)$ operations.
Maximizing the ELBO jointly over the membership probabilities
$\vq=(q_i(a))_{i,a}$ and the parameters $(\pintb,\pzb)$ yields variational
maximum-likelihood estimates $\widehat{\pintb}_t$ and membership
probabilities $\widehat{\vq}_t$.
We estimate the model by alternating between updates of membership
probabilities and model parameters.
\citet{zhouxu2026variational} provide the ELBO and the variational
expectation-maximization (EM) procedure.
\citet{xu2024heterogeneous} provide simulation evidence on the approach's
finite-sample accuracy.

As
under CES, we obtain standard errors by inverting an information matrix
evaluated at the fitted parameters.
Under WSBM, this matrix is the curvature of the ELBO with respect to
$\pintb$, holding the fitted membership probabilities $\widehat{\vq}_t$
fixed, so the estimated standard errors $\widehat s_{ab,t}$ measure
uncertainty about $\pint_{ab}$ as if memberships were known; uncertainty
about individuals' types is carried by $\widehat{\vq}_t$.
Section~\ref{subsec:statistical_foundations} gives the asymptotic
justification.

\begingroup
\subsection{\texorpdfstring{Asymptotic Foundations for Sequential Network Formation}{Asymptotic Foundations for Sequential Network Formation}}
\label{subsec:statistical_foundations}

This subsection develops the asymptotic theory of learning under adaptive
assignment, with a fixed number $T$ of adaptive batches and a growing number
of interactions per batch.
Within a batch, the network is fixed before the outcomes are observed,
and standard asymptotic arguments apply.
Across batches they need not.
Each network depends on earlier outcomes, so the information a batch carries
about each parameter is itself random, and estimates that combine batches need
not be asymptotically normal \citep{zhang2020inference}.
Assignments, however, require only the posterior given the observed history.
The posterior conditions on the networks that were realized, and we show that
it takes the same form as when networks are fixed in advance.
We also show that sequential updating and full-history re-estimation yield the
same posterior, and that regret per interaction vanishes as the batch size
grows.
Appendix~\ref{app:asymptotic_representation} states the conditions and gives the proofs.

Our starting point is within-batch local asymptotic normality (LAN):
under the stated conditions and conditional on
the history and the assigned network, as well as the types under WSBM,
the batch's likelihood has a local Gaussian approximation, and the
batch estimates are approximately normally distributed around the true
parameter values, with precision depending on the number of interactions
associated with each parameter.
For CES with a fixed pool, both results follow from standard
likelihood theory for the transformed parameter vector $\cespb$, under
regularity conditions
\citep{van2000asymptotic}.
For WSBM with a fixed number of types, \citet{zhouxu2026variational}
show that, under regularity and separation conditions, the variational
estimator of the type-pair parameters is asymptotically equivalent to the
maximum likelihood estimator with observed types
(Lemma~\ref{lem:variational}).

We build on these results to characterize learning across batches
whose assignments depend on earlier outcomes. We show that the within-batch
log-likelihood ratios add up to give batched LAN
(Proposition~\ref{prop:gaussian_representation}(i)). From this result we
derive a $(T+1)$-stage Gaussian limit experiment in which the batch estimates
of Section~\ref{subsec:cycle_estimation} serve as signals.
In the limit, each batch provides a Gaussian signal whose precision is
determined by that batch's network
(Proposition~\ref{prop:gaussian_representation}(ii)--(iii)).
By the representation theorem of \citet{hirano2023asymptotic},
learning under adaptive assignment can be analyzed in this limit experiment.

Adaptive assignment enters the limit experiment only through this precision: a batch's network determines how
informative the interactions in that batch are about each parameter.
Under WSBM, when the conditions of Lemma~\ref{lem:variational} hold,
the estimated standard error $\widehat s_{ab,t}$ from
Section~\ref{subsec:cycle_estimation} behaves as if types were observed
\citep[Corollary~4]{zhouxu2026variational}. In particular,
\[
\widehat s_{ab,t}^{-2}
\approx \m_{ab,t}\,\FI(a,b),
\]
where $\m_{ab,t}$ is the number of interactions assigned to type pair
$(a,b)$ in batch $t$, and $\FI(a,b)$ is the Fisher information about
$\pint_{ab}$ from one such interaction.
Precision
is thus proportional to the number of interactions assigned to the type pair.
Under
CES, the assigned interactions likewise determine the Fisher information
matrix for $\cespb$.

Within this limit experiment, the
accumulated signals and their precisions are sufficient for the local
production parameters under every policy (Corollary~\ref{cor:exact_update}).
Sequential updating carries exactly these quantities forward, so it yields
the same posterior as full-history re-estimation, given the same history and
a common Gaussian prior, and earlier observations need not be analyzed again.
Both procedures apply the same assignment rule to this posterior and therefore
correspond to the same decision rule in the limit experiment.
This equivalence is asymptotic.
Section~\ref{subsec:simulation_specification} compares the two procedures'
regret in finite samples.

Finally,
under either procedure, assignment regret is bounded by the error with which
the posterior predicts pair means (Proposition~\ref{prop:regret_band}).
Whenever the chosen network maximizes the predicted total outcome, regret per
interaction is at most twice the largest such error: one for underrating the best network and one for overrating the chosen one.
The standard errors of these predictions fall as precision accumulates,
both with batch size and across batches.
Under the proposition's assumptions,
\[
\frac{\mathrm{regret}_{t+1}}{\m}=O_{\mathrm P}(\m^{-1/2})
\]
for both WSBM and CES.
Thus, for a fixed number of batches, regret per interaction vanishes
as batch size grows.

\par\endgroup

\subsection{\texorpdfstring{Sequential Belief Updating and Outcome Prediction}{Sequential Belief Updating and Outcome Prediction}}
\label{subsec:bayesian_update}

For each specification, we now give the belief state, the rule that
updates it after each batch, and the predicted pair outcomes it implies.
The update follows the limit experiment, in which the posterior is Gaussian
and is updated by adding each batch's precision.
SBA applies this update to each batch's estimates and standard errors.

\subsubsection*{CES Belief Updating}\phantomsection
\label{subsec:ces_updating}

\begingroup
Under
CES, we approximate the posterior of each element $\cesp_r$ of the transformed
parameter vector $\cespb$ (Section~\ref{subsec:ces_estimation}) by a Gaussian
belief:
\[
\mathcal{B}_t^{\mathrm{CES}}:\quad
\prod_r\mathcal{N}\!\left(\cesp_r;\widetilde\cesp_{r,t},
\widetilde s_{r,t}^{2}\right),
\]
with
prior $\mathcal{N}(\widetilde\cesp_{r,-1},\widetilde s_{r,-1}^{2})$ before
the exploratory batch.
After each batch, we update this belief with the batch estimate
$\widehat\cesp_{r,t}$ and its standard error $\widehat s_{r,t}$, treating the
estimate as a Gaussian signal about $\cesp_r$:
\begin{equation}
\label{eqn:ces_gaussian_update}
\widetilde s_{r,t}^{-2}
=\widetilde s_{r,t-1}^{-2}+\widehat s_{r,t}^{-2},
\qquad
\widetilde\cesp_{r,t}
=\widetilde s_{r,t}^{2}
\left(\frac{\widetilde\cesp_{r,t-1}}{\widetilde s_{r,t-1}^{2}}
+\frac{\widehat\cesp_{r,t}}{\widehat s_{r,t}^{2}}\right).
\end{equation}
The
precisions add, and the new mean is a precision-weighted average of the
previous mean and the batch estimate.
When a batch carries no information about an element
$\cesp_r$, we leave the belief about it unchanged, which
corresponds to a batch precision of zero in
Equation~\eqref{eqn:ces_gaussian_update}.
This update simplifies exact joint Gaussian updating
(Corollary~\ref{cor:exact_update}): it keeps a mean and a variance for each
parameter and ignores the covariances between parameters.
\endgroup

To
predict the outcome of a candidate pair $e=(i,i')$, we evaluate the CES
function at the belief means $\tilde{\eta}_{i,t}$, $\tilde{\eta}_{i',t}$,
$\tilde{\rho}_t$, and $\tilde{\kappa}_t$:
\begin{equation}
\label{eqn:posterior_predictive_ces}
\widetilde{\lvl}_{e,t}^{\mathrm{CES}}
\defeq
\lvl_e(\widetilde{\cespb}_t)=
\cesmean_{\tilde{\rho}_t,\logistic(\tilde{\kappa}_t)}
\!\left(
g^{-1}(\tilde{\eta}_{i,t}),
g^{-1}(\tilde{\eta}_{i',t})
\right).
\end{equation}
The
posterior expected outcome has no closed form, because the CES function is
nonlinear; hence, we use this plug-in value in its place.

\subsubsection*{WSBM Belief Updating}\phantomsection
\label{subsec:wsbm_updating}

Under
WSBM with a given number of types $K$, the belief state combines a Gaussian belief about each type-pair parameter $\pint_{ab}$,
of the same form as the CES beliefs, with the probability $\tilde q_{i,t}(a)$
that each individual $i$ belongs to type $a$:
\[
\mathcal{B}_t^{\mathrm{WSBM}}:\quad
\prod_{a=1}^{K}\prod_{b=1}^{K}
\mathcal{N}(\pint_{ab};\tilde{\pint}_{ab,t},\tilde s_{ab,t}^{2})
\prod_{i=1}^{\n}\tilde q_{i,t}(\Z_i).
\]
Here, setting $t=-1$ gives the priors before the exploratory batch,
and the Gaussian product runs over $a\leq b$ when roles are interchangeable.

Because type labels are arbitrary, separate batch fits may label the
same type differently.
Before updating, we therefore relabel each batch fit so that its labels agree
with those of the exploratory batch.\footnote{For the first adaptive
batch, we choose the permutation that brings the fit's type-pair parameter
estimates closest to those of the exploratory batch.
For later batches, we choose the permutation $\tau$ that maximizes agreement
with the accumulated membership probabilities, measured by
$\sum_{i=1}^{\n}\sum_{a=1}^{K}\tilde q_{i,t-1}(a)\widehat q_{i,t}(\tau(a))$.
The same permutation reorders the parameter estimates, their standard errors,
and the membership probabilities.}
We
then
update each type-pair parameter by
Equation~\eqref{eqn:ces_gaussian_update}, with $\pint_{ab}$ in place of
$\cesp_r$.
Under this update, the belief about a type pair changes little when
the pair has few interactions in the batch, and not at all when it has none.
\begingroup
Given the history, the assigned network, and the types, each batch
contributes a new likelihood factor. We approximate the evidence on each
individual's type by the batch's fitted membership probabilities and
multiply them by the accumulated beliefs
\citep{kittler1998combining,broderick2013streaming}. This gives
\begin{equation}
\label{eqn:q_update}
\tilde q_{i,t}(a)
=
\frac{
\tilde q_{i,t-1}(a)\,\widehat q_{i,t}(a)
}{
\sum_{c=1}^{K}\tilde q_{i,t-1}(c)\,\widehat q_{i,t}(c)
},
\qquad a=1,\dots,K.
\end{equation}
\endgroup
Each
batch thus adds evidence on an individual's type, and the belief concentrates
on the type that successive batches support.
When each batch satisfies Lemma~\ref{lem:variational}(ii) and we start
from a uniform prior, the accumulated beliefs recover memberships
exponentially fast as the average number of interactions per individual
grows (Proposition~\ref{prop:gaussian_representation}(iii)).

To
predict the outcome of a candidate pair $e=(i,i')$, we first compute the
expected outcome $\widetilde{\lvl}_{ab,t}$ of each type pair from its Gaussian
belief.
It equals $\tilde{\pint}_{ab,t}$ for continuous outcomes and
$\exp(\tilde{\pint}_{ab,t}+\tilde s_{ab,t}^{2}/2)$ for count outcomes; for
binary outcomes, we use the plug-in value $\logistic(\tilde{\pint}_{ab,t})$,
which avoids the logistic-normal integral.
We then average over the possible types of the two individuals, using their
membership probabilities as weights:
\begin{equation}
\label{eqn:posterior_predictive_wsbm}
\widetilde{\lvl}_{e,t}^{\mathrm{WSBM}}
\defeq
\sum_{a=1}^{K}\sum_{b=1}^{K}
\tilde q_{i,t}(a)\tilde q_{i',t}(b)\widetilde{\lvl}_{ab,t}
=
\tilde{\vq}_{i,t}^{\trans}
\widetilde{\lvlb}_t
\tilde{\vq}_{i',t},
\end{equation}
where
$\widetilde{\lvlb}_t$ is the $K\times K$ matrix of the
$\widetilde{\lvl}_{ab,t}$ and $\tilde{\vq}_{i,t}$ is the vector of individual
$i$'s membership probabilities.
The prediction reflects the remaining uncertainty about each
individual's type.

\section{Robust Learning with Limited Within-Batch Variation and an Unknown Number of Types}
\label{sec:extensions}

We
extend SBA to address two challenges common to learning latent structure from
adaptively collected data.
First, as assignments concentrate on pairs with high predicted outcomes, later
batches offer limited variation, and estimation from a single batch becomes
unstable.
Section~\ref{subsec:reference_updating} develops sequential reference-batch
updating, which stabilizes estimation in such batches.
Second, the number of WSBM types is rarely known, and a poor initial choice is
hard to correct once learning has begun.
Section~\ref{subsec:model_averaging} adapts Bayesian model averaging to
sequential updating, so that the planner need not fix the number of types in
advance.
Both extensions leave the network formation problem and the assignment rule
unchanged.

\subsection{\texorpdfstring{Sequential Reference-Batch Updating}{Sequential Reference-Batch Updating}}
\label{subsec:reference_updating}

As assignments concentrate in later batches,
individuals under CES repeatedly meet partners with similar
characteristics; under WSBM, some type pairs with low predicted
outcomes are rarely observed.
A fit to such a batch alone can be poorly conditioned and numerically
unstable.
Sequential reference-batch updating stabilizes estimation by fitting each
batch together with retained exploratory data.
It then removes the contribution of those data from the belief update, so
that they are not counted twice.

Formally,
the planner retains earlier data, in our implementation the exploratory batch,
as a \emph{reference batch},
$(\mathcal{A}_{\mathrm{ref}},\mathcal{D}_{\mathrm{ref}})$.
For each later batch $t$, we compute two fits: one to the pooled data
$\mathrm{ref}\cup t$ and one to the reference batch alone.
The reference-only fit is used to remove the reference batch's contribution
from the pooled fit, which leaves the batch-$t$ signal.
The removal amounts to applying the Bayesian update in reverse.
Under CES, the reference-only fit is computed once.
Under WSBM, we recompute it for each batch because learning more about
one individual's type can change what an earlier interaction tells us
about the other's type.

\paragraph{Gaussian Parameter Updates.}
Consider
an element $\cesp_r$ of the transformed CES parameter vector, with estimates
and standard errors
$(\widehat\cesp_{r,\mathrm{ref}},\widehat s_{r,\mathrm{ref}})$ from the
reference-only fit and
$(\widehat\cesp_{r,\mathrm{ref}\cup t},\widehat s_{r,\mathrm{ref}\cup t})$
from the pooled fit.
The Gaussian update in Equation~\eqref{eqn:ces_gaussian_update} adds
precisions and precision-weighted estimates across batches, so the reference
batch's contribution is removed by subtraction:
\begin{equation} \label{eqn:reference_update}
\widehat s_{r,t}^{-2}
\defeq\widehat s_{r,\mathrm{ref}\cup t}^{-2}-\widehat s_{r,\mathrm{ref}}^{-2},
\qquad
\widehat\cesp_{r,t}
\defeq\widehat s_{r,t}^{2}
\left(
\frac{\widehat\cesp_{r,\mathrm{ref}\cup t}}{\widehat s_{r,\mathrm{ref}\cup t}^{2}}
-\frac{\widehat\cesp_{r,\mathrm{ref}}}{\widehat s_{r,\mathrm{ref}}^{2}}
\right).
\end{equation}
If the estimated precision difference is positive, this signal
replaces the single-batch estimate in Equation~\eqref{eqn:ces_gaussian_update}.
Otherwise, we assign it zero precision and leave the belief about the
parameter unchanged.
The
subtraction is exact in the Gaussian limit experiment
(Corollary~\ref{cor:exact_update}), and the same construction applies to each
WSBM type-pair parameter $\pint_{ab}$.

\paragraph{Membership Updates under WSBM.}
Equation~\eqref{eqn:q_update} combines membership probabilities by
multiplication. We reverse this operation by dividing the pooled
membership probabilities by their reference-only counterparts.
The resulting ratio approximates the evidence from batch $t$ alone.
Let $\tilde q_{i,t-1}^{*}(a)$ denote the accumulated belief after the
reference batch's contribution is replaced by that of the recomputed
reference-only fit. We update it as
\begin{equation} \label{eqn:seqep_damping}
\tilde q_{i,t}(a)\propto
\tilde q_{i,t-1}^{*}(a)
\left[
\frac{\widehat q_{i,\mathrm{ref}\cup t}(a)}
     {\widehat q_{i,\mathrm{ref}}(a)}
\right]^\beta,
\end{equation}
where $\beta\in(0,1]$ dampens the update to reduce sensitivity to
estimation noise.

\subsection{Model Averaging over the Number of Types}
\label{subsec:model_averaging}

Any
model with a finite number of latent types, including WSBM and finite mixture
models more generally, requires the number of types $K$ to be specified.
When the data are fixed, $K$ can be selected after all of them are observed.
Under adaptive learning, $K$ must be chosen before learning begins, when only the
exploratory data offer guidance, and a poor choice is hard to correct
later: beliefs formed under one number of types do not carry over to another.
We therefore extend SBA so that the planner need not commit to a single $K$.
The extension builds on the recursive form of Bayesian model averaging
\citep{hoeting1999bayesian,raftery2010online}, which updates model weights by
the predictive likelihood of each new observation.
Here the models are SBA runs with different values of $K$, each with its own
belief state.
After each adaptive batch, the candidates are reweighted by their log predictive scores, and the next network is formed from the weighted
average of their predicted pair outcomes.

Let
$\mathcal{K}$ be a finite set of candidate numbers of types.
For each $K\in\mathcal{K}$, we maintain a WSBM belief $\mathcal{B}_t^{(K)}$,
updated as in Sections~\ref{subsec:bayesian_update}
and~\ref{subsec:reference_updating}, and a model weight $w_t(K)$.
All candidates start from the same exploratory batch,
with uniform prior weights $w_0(K)=1/|\mathcal{K}|$ in our
implementation.
After each later batch $t$, we score each candidate on the batch's outcomes under its previous beliefs $\mathcal{B}_{t-1}^{(K)}$ and update the weights:
\begin{align}
S_t(K)
&=
\frac{1}{\m}\sum_{j=1}^{\m}\log\!\Biggl[
\sum_{a=1}^{K}\sum_{b=1}^{K}
\tilde q_{i_1(j,t),t-1}^{(K)}(a)\,
\tilde q_{i_2(j,t),t-1}^{(K)}(b)\,
\widetilde p_K\!\left(
Y_{j,t}\,|\,a,b,\mathcal{B}_{t-1}^{(K)}
\right)
\Biggr],
\label{eqn:k_predictive_score}\\
w_t(K)
&=
\frac{w_{t-1}(K)\exp\{\alpha^{\mathrm{BMA}}\,S_t(K)\}}
{\sum_{K'\in\mathcal{K}}w_{t-1}(K')\exp\{\alpha^{\mathrm{BMA}}\,S_t(K')\}},
\label{eqn:k_sequential_weight}
\end{align}
where
$\widetilde p_K(y\,|\,a,b,\mathcal{B}_{t-1}^{(K)})$ is candidate $K$'s
predictive density, or mass function, for an outcome between types $a$ and
$b$, which integrates the outcome likelihood over the Gaussian belief about
$\pint_{ab}$, and the inner sums average over the two individuals' membership
probabilities.

The score $S_t(K)$ is candidate $K$'s average log predictive
density per interaction, a composite log-likelihood
\citep{varin2011overview}.
The tuning parameter $\alpha^{\mathrm{BMA}}\geq 0$, chosen by the
researcher, sets how strongly the weights respond to differences in scores; at
zero, the weights stay uniform.
At $\alpha^{\mathrm{BMA}}=\m$, Equation~\eqref{eqn:k_sequential_weight} is
Bayes' rule for $\m$ independent observations; because interactions share
individuals and parameters, this overstates the evidence in a batch and
concentrates the weights too quickly.
We set $\alpha^{\mathrm{BMA}}=\n/2$, the largest number of interactions in
which no individual appears twice.
Each candidate still learns from all $\m$ interactions.

\begingroup
\clubpenalty=10000
For
assignment, each candidate predicts the outcome
$\widetilde{\lvl}_{e,t}^{(K)}$ of every pair $e$ from its updated belief by
Equation~\eqref{eqn:posterior_predictive_wsbm}, and we weight these
predictions by the model weights:
\begin{equation}
\label{eqn:k_average_action}
\widetilde{\lvl}_{e,t}^{\mathrm{BMA}}
=
\sum_{K\in\mathcal{K}}
w_t(K)\,\widetilde{\lvl}_{e,t}^{(K)}.
\end{equation}
The planner uses these averaged predictions as link weights in
Equation~\eqref{eqn:pairing_program}, choosing the next network to maximize
its predicted total outcome while accounting for uncertainty about $K$.
\par\endgroup

\section{Simulation Evidence} \label{sec:numerical}

This section evaluates the finite-sample performance of SBA through Monte Carlo
experiments.
The experiments assess how quickly SBA reduces assignment regret, how it
compares with benchmark policies, and how robust its gains are to three
complications common in applications: model misspecification, an unknown number
of latent types, and turnover among individuals.
Section~\ref{subsec:simulation_specification} runs SBA under both
specifications in four designs, which combine CES and WSBM data-generating
processes (DGPs) with continuous and binary outcomes.
It also examines how closely SBA matches full-history re-estimation in
finite samples.
Section~\ref{subsec:simulation_benchmarks} adds the benchmark policies,
Section~\ref{subsec:simulation_bma} treats the number of types as unknown, and
Section~\ref{subsec:simulation_turnover} introduces turnover.

All experiments use $n=100$ individuals and $100$ Monte Carlo replications.
Each replication consists of eight batches: an exploratory batch zero with
random assignment, followed by seven adaptive batches.
Every batch satisfies the participation and repeated-pairing constraints in
Equation~\eqref{eqn:pairing_constraints}, with $\bar r=1$.
Within each replication, policies share the individual pool and batch zero and
are evaluated against the same oracle.

SBA starts from uninformative priors: Gaussian beliefs with zero precision and
uniform membership probabilities over types.
It updates beliefs as in Sections~\ref{subsec:bayesian_update}
and~\ref{subsec:reference_updating}, with batch zero as the reference batch and
damping factor $\beta=0.8$ in the WSBM membership update
(Equation~\eqref{eqn:seqep_damping}).
We refer to SBA under the two specifications as CES--SBA and WSBM--SBA, and to
their full-history counterparts as full-history CES and full-history WSBM.

Batch regret, defined in Equation~\eqref{eqn:cumulative_regret}, is the
expected outcome forgone relative to the oracle and excludes outcome noise.
We compute the oracle by solving Equation~\eqref{eqn:pairing_program}
with the true pair means and a relative optimality tolerance of at most $0.1\%$.
For each design, we report $P_t$: mean regret in batch $t$ across replications,
as a percentage of mean regret under random assignment, which is measured in
batch zero.
Hence $P_0=100$ by construction
and $P_t=0$ for the oracle.
Random assignment draws new networks in every batch.
With $100$ replications, its $P_t$ in later batches can deviate slightly from
100.

\subsection{Performance under Model (Mis)specification}
\label{subsec:simulation_specification}

Throughout this subsection, the WSBM specification fixes the number of types at
$K=3$.
We generate Gaussian outcomes and binary outcomes
$Y_j\sim\mathrm{Bernoulli}(\lvl_{e_j})$, each under a CES DGP and a WSBM DGP.
With Gaussian outcomes, each batch contains $m=750$ interactions, with 14--16
interactions per individual.
With binary outcomes, which carry less information per interaction, each batch contains $m=1{,}500$ interactions, with
29--31 per individual.
Within each design, the batch size is the same for all policies.

Under the CES DGPs, expected pair outcomes are
$\lvl_e=\cesmean_{\rho_0}(\Z_i,\Z_{i'})$ for a pair $e=(i,i')$.
With continuous outcomes, the $100$ individual fixed effects are evenly spaced
on $[0.50,7.75]$, $\rho_0=-2$, and the noise standard deviation is
$\sigma_0=2$.
With binary outcomes, the success probabilities take the same form, with fixed
effects evenly spaced on $[0.05,0.95]$ and $\rho_0=-4$.
With $\rho_0$ negative, a pair's expected outcome is close to the lower of its
two fixed effects (Section~\ref{subsec:models}).
Who is paired with whom therefore matters: expected total outcomes are highest
when individuals with similar fixed effects are paired.

Under the WSBM DGPs, each individual's type is drawn independently with
probabilities $\pzb_0=(0.4,0.3,0.3)$ and remains fixed throughout the
experiment.
The type-pair mean matrix and noise standard deviation for continuous outcomes,
and the type-pair success-probability matrix for binary outcomes, are
\[
\lvlb_0^{G}=
\begin{pmatrix}
3.00&4.50&1.50\\
4.50&2.50&3.50\\
1.50&3.50&2.00
\end{pmatrix},
\quad \sigma_0=1.5,
\qquad
\lvlb_0^{B}=
\begin{pmatrix}
0.50&0.75&0.15\\
0.75&0.40&0.60\\
0.15&0.60&0.30
\end{pmatrix}.
\]
In both matrices, types 1 and 2 are cross-type complements, as are types 2 and 3: each produces more
with the other than with its own type.
For example, two work styles may complement each other in a team, or two
people's lifestyle preferences may fit together in a social tie.

\begin{figure}[!htb]
    \centering
    \captionsetup{font=small}
    \includegraphics[width=\linewidth]{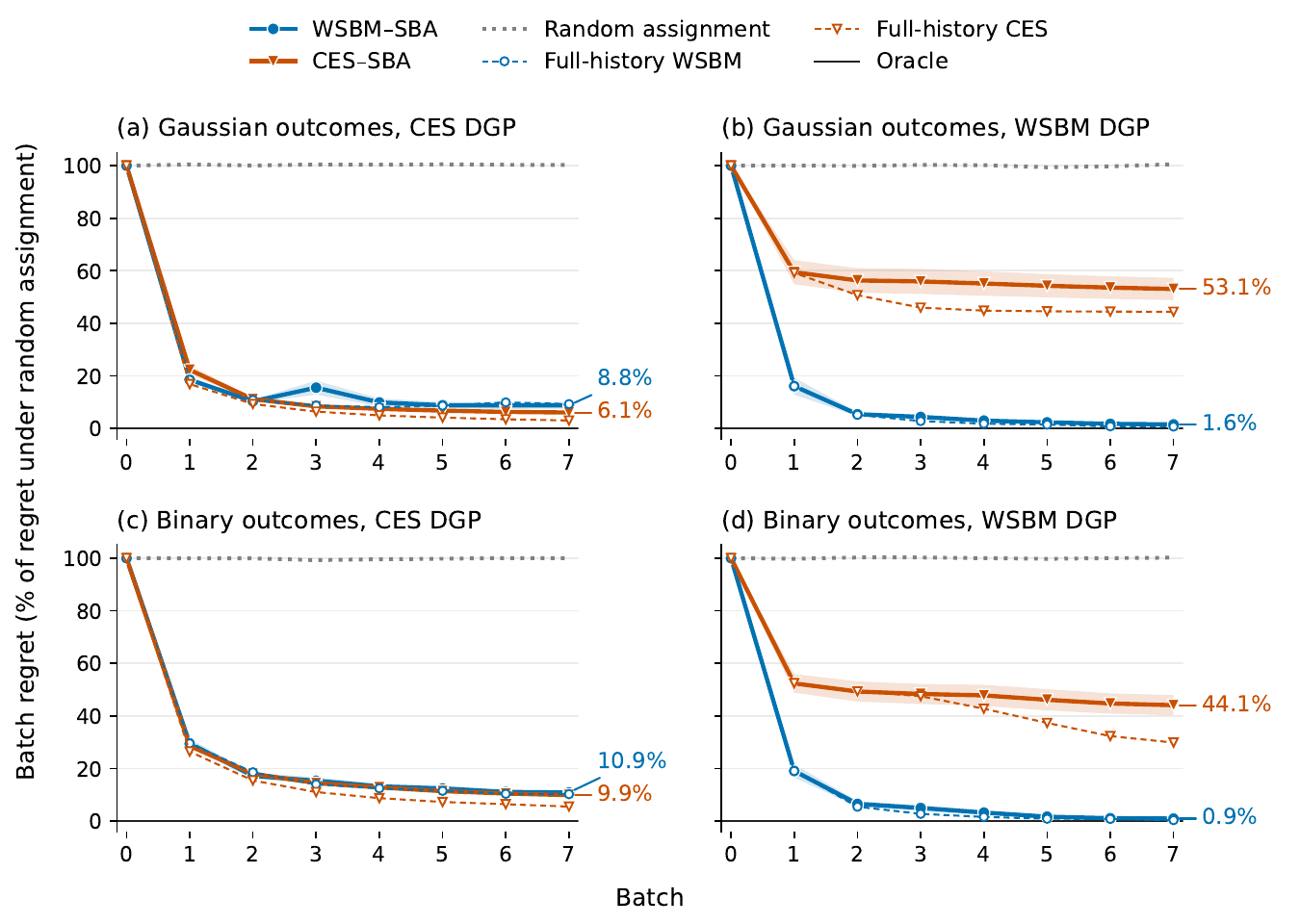}
    \caption{Batch regret with Gaussian (top) and binary (bottom) outcomes
    under the CES DGP (left) and the three-type WSBM DGP (right),
    for SBA and full-history re-estimation under the CES and three-type WSBM specifications.
    Solid lines show SBA, and dashed lines show full-history re-estimation.
    Curves show $P_t$, mean batch regret as a percentage of regret under random assignment. Shaded
    bands indicate pointwise $95\%$ Monte Carlo confidence intervals for SBA.
    Labels give the batch-seven regret of SBA, $P_7$.}
    \label{fig:simulation_sba}
\end{figure}

Figure~\ref{fig:simulation_sba} reports
$P_t$ for the continuous and binary designs.
Misspecification has asymmetric consequences.
Under the CES DGPs, where WSBM is misspecified, SBA removes about $90\%$ of the
regret of random assignment by batch seven under either specification, and
WSBM--SBA is within three percentage points of CES--SBA.
Because WSBM lets type-pair means vary freely, three types approximate the CES
pair means closely enough to preserve most of the assignment gains.
Under the WSBM DGPs, where CES is misspecified, WSBM--SBA leaves less than
$2\%$ of that regret, whereas CES--SBA leaves about half.
In these designs, some cross-type pairs have higher expected outcomes than
both corresponding same-type pairs, a pattern CES rules out.

In the Gaussian limit, sequential updating and full-history re-estimation
use the same information about the production parameters
(Section~\ref{subsec:statistical_foundations}).
In finite samples, the two are nearly indistinguishable for WSBM.
The batch-seven regret of WSBM--SBA is within one percentage point of that of
full-history WSBM in every design, whether or not WSBM is correctly specified.
For CES, the gap depends on the specification.
Under the CES DGPs, CES--SBA is within $3$--$4$ percentage points of
full-history CES.
Under the WSBM DGPs, the gap widens to $9$--$14$ points, and even full-history
CES leaves $30\%$--$44\%$ of the regret of random assignment.
Using more data in each update therefore does not make up for a misspecified
model.

\subsection{Comparison with Benchmark Policies}
\label{subsec:simulation_benchmarks}

We next compare SBA with three classes of benchmarks: explore-then-commit policies, an
unstructured bandit, and heuristic rules.
The comparison uses the four designs of
Section~\ref{subsec:simulation_specification}.
Every policy forms each network by solving the network formation problem in
Equation~\eqref{eqn:pairing_program}, so the policies differ only in the link
weights they supply.
Explore-then-commit uses random assignment for one, two, or three batches, estimates
the same specification as SBA once from those batches, and keeps the resulting
assignment in all remaining batches.
The unstructured bandit applies Thompson sampling with every candidate pair as
a separate arm, so it learns a pair's mean only from that pair's own outcomes.
Five heuristic rules use no production model: positive assortative assignment,
which pairs individuals with similar average past outcomes; negative
assortative assignment, which pairs individuals with dissimilar ones; pairing
across the top and bottom halves of the ranking by average past outcome;
keeping the better half of the current pairs and re-pairing the rest at random;
and win-stay, lose-shift, which keeps a pair only if its latest outcome exceeds
the batch-zero mean.
Appendix~\ref{app:benchmarks} defines each policy.

\begin{table}[!tb]
    \centering
    \captionsetup{font=small}
    \caption{Average regret of SBA and the benchmark policies.}
    \label{tab:simulation_benchmarks}
    \small
    \begin{tabular}{lcccc}
    \toprule
     & \multicolumn{2}{c}{Continuous outcomes} & \multicolumn{2}{c}{Binary outcomes} \\
    \cmidrule(lr){2-3}\cmidrule(lr){4-5}
     & CES DGP & WSBM DGP & CES DGP & WSBM DGP \\
    \midrule
    WSBM--SBA & 11.9 (0.4) & 4.9 (0.3) & 15.9 (0.4) & 5.5 (0.3) \\
    Explore-then-commit WSBM, one batch & 18.6 (0.5) & 15.9 (1.6) & 29.5 (0.8) & 20.1 (1.5) \\
    Explore-then-commit WSBM, two batches & 24.2 (0.4) & 16.4 (0.3) & 30.0 (0.4) & 17.1 (0.4) \\
    Explore-then-commit WSBM, three batches & 35.2 (0.2) & 29.0 (0.3) & 38.8 (0.2) & 29.1 (0.3) \\
    \addlinespace
    CES--SBA & 9.9 (0.3) & 54.2 (1.9) & 14.8 (0.3) & 48.0 (1.9) \\
    Explore-then-commit CES, one batch & 16.7 (0.3) & 58.7 (2.1) & 26.7 (0.5) & 52.5 (1.7) \\
    Explore-then-commit CES, two batches & 22.1 (0.1) & 57.3 (1.4) & 26.8 (0.2) & 55.5 (1.0) \\
    Explore-then-commit CES, three batches & 32.9 (0.1) & 61.9 (0.7) & 35.8 (0.1) & 63.0 (0.8) \\
    \addlinespace
    Unstructured bandit & 81.8 (0.1) & 76.3 (0.8) & 83.0 (0.1) & 70.0 (0.6) \\
    Best heuristic rule & 21.9 (0.2) & 57.2 (0.6) & 22.5 (0.3) & 51.0 (1.1) \\
    Random assignment & 100 & 100 & 100 & 100 \\
    \bottomrule
    \end{tabular}

    \vspace{4pt}
    \parbox{0.92\linewidth}{\footnotesize \textit{Notes.} Entries are the average of $P_t$ over the seven adaptive batches across $100$ replications, with Monte Carlo standard errors in parentheses. The table uses a set of replications separate from that of Figure~\ref{fig:simulation_sba}. The random-assignment row gives the batch-zero baseline. Standard errors treat mean batch-zero regret as fixed. For explore-then-commit, the number of batches is the number of exploratory batches, including batch zero. The heuristic row reports the rule with the lowest average regret in that design. Table~\ref{tab:benchmarks_full} reports each heuristic rule.}
\end{table}

Table~\ref{tab:simulation_benchmarks} reports each policy's average $P_t$ over
the seven adaptive batches.
Under either specification, SBA has lower average regret than
explore-then-commit with the same specification in every design, for every
number of exploratory batches.
The best number differs across designs and would be unknown in practice,
whereas SBA requires no such choice.
With the flexible specification, the gain is large: the average regret of
WSBM--SBA is less than two-thirds of that of the best explore-then-commit WSBM
policy under the CES DGPs, and less than one-third under the WSBM DGPs.
The unstructured bandit removes less than a third of the regret of random
assignment: the eight batches contain fewer than three observations per
candidate pair on average.
The best heuristic rule depends on the DGP.
Pairing similar individuals is best under the CES DGPs but worse than random
assignment under the WSBM DGPs.
Both SBA specifications have lower average regret than the best
heuristic in each design. Under the WSBM DGPs, however, CES--SBA improves
on the best heuristic by only about three percentage points, compared
with more than 45 points for WSBM--SBA.
When the DGP is unknown, the flexible specification is therefore the safer
choice.

\subsection{Performance with an Unknown Number of Types}
\label{subsec:simulation_bma}

The number of types is rarely known in applications.
We therefore examine what a wrong choice of $K$ costs and whether Bayesian
model averaging (BMA; Section~\ref{subsec:model_averaging}) avoids that cost,
comparing SBA with fixed values of $K$ against SBA with BMA.
We use five types instead of the three of
Section~\ref{subsec:simulation_specification}, so that the fixed values of $K$
include several below the true number as well as above it.
The DGP is a Gaussian WSBM with independent, uniform
type draws, noise standard deviation
$\sigma_0=1.5$, and mean matrix
\[
\lvlb_0=
\begin{pmatrix}
1.00&1.25&5.50&4.95&2.00\\
1.25&1.50&1.75&6.60&5.85\\
5.50&1.75&2.00&2.25&6.70\\
4.95&6.60&2.25&2.50&2.75\\
2.00&5.85&6.70&2.75&3.00
\end{pmatrix}.
\]
Within-type means are low, and each type has two high-output partner types, so
merging any two types would misprice some pairings.
Each batch contains $m=750$ interactions, with
14--16 per individual.
The fixed-$K$ policies use $K\in\{2,3,4,5,6,8,10\}$, and BMA averages over
$\mathcal K=\{2,\ldots,10\}$, starting from uniform model weights.
We set $\alpha^{\mathrm{BMA}}=\n/2$.

\begin{figure}[!htb]
    \centering
    \captionsetup{font=small}
    \includegraphics[width=0.75\linewidth]{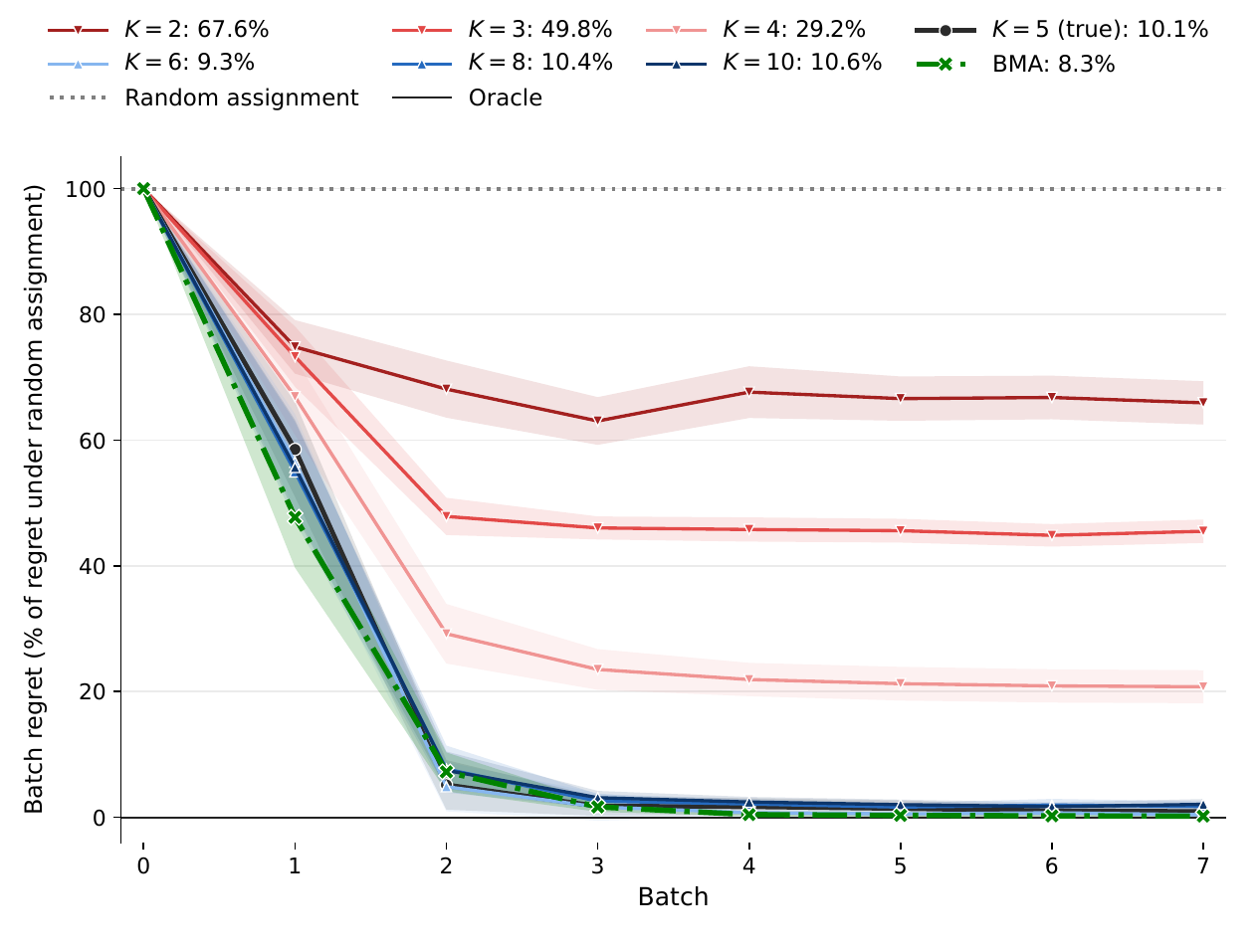}
    \caption{Batch regret under the five-type Gaussian WSBM DGP for SBA with
    fixed $K$ and with Bayesian model averaging (BMA).
    Curves show $P_t$, mean batch regret as a percentage of regret under random assignment;
    shaded bands indicate pointwise $95\%$ Monte Carlo confidence intervals.
    The legend reports each policy's mean $P_t$ over batches one through seven.}
    \label{fig:simulation_bma_k}
\end{figure}

Figure~\ref{fig:simulation_bma_k} shows that underestimating $K$ is costly,
whereas overestimating it is nearly harmless.
Averaged over the seven adaptive batches, $P_t$ falls from
$67.6\%$ at $K=2$ to
$29.2\%$ at $K=4$, compared with
$9.3\%$--$10.6\%$ at the true $K=5$ and at each
larger value.
Too few types merge distinct interaction patterns, so the model assigns the
same predicted outcome to pairs with different expected outcomes.
A model with extra types can still represent the true interaction
structure by splitting a type into groups with identical outcome distributions.
BMA achieves the lowest average $P_t$ at $8.3\%$. It reduces average
regret by $1.1$ percentage points ($\mathrm{SE}=0.5$) relative to the
best fixed choice ($K=6$) and by $1.8$ points ($\mathrm{SE}=0.5$)
relative to the true $K=5$.
In batch two it trails these two choices, and from batch four on it
has the lowest regret, falling to $0.2\%$ by batch seven.
The weights shift toward the values of $K$ that preserve the true type
structure.
In batch seven, $K=5$ and $K=6$ together receive $84\%$ of the weight on
average, and $K\leq4$, where regret is high, receives less than $0.1\%$.
The planner therefore need not fix the number of types before adaptive learning
begins.

\subsection{Performance under Turnover}
\label{subsec:simulation_turnover}

Turnover is common in applications: employees join and leave teams, and
users arrive at and depart from online learning platforms.
For a planner, turnover means that what has been learned about the pool
goes out of date.
The individuals it has learned about leave, and newcomers arrive about whom it
knows nothing.
We examine whether the assignment gains of SBA persist under turnover, and
what a planner loses by estimating once and then no longer learning.
We use the four designs of Section~\ref{subsec:simulation_specification} and
the correct specification ($K=3$ for WSBM).
Before each adaptive batch, a randomly chosen $5\%$, $10\%$, or $15\%$ of the
individuals exit and are replaced by newcomers, who draw fixed effects
uniformly from the CES interval of
Section~\ref{subsec:simulation_specification}, or types from the WSBM type
shares.
SBA keeps its beliefs about the remaining individuals and the production
parameters and starts each newcomer from the uninformative prior.
Explore-then-commit with one exploratory batch estimates the model once
from batch zero.
As the pool changes, it recomputes the assignment with these estimates held
fixed.
Under WSBM, both policies initially assign newcomers uniform type
probabilities. Under CES, SBA uses the current median fixed-effect estimate,
whereas explore-then-commit uses the batch-zero median. Only SBA updates its
beliefs about newcomers as their outcomes arrive.
The oracle is recomputed for the current pool in each batch.

\begin{figure}[!tb]
    \centering
    \captionsetup{font=small}
    \includegraphics[width=\linewidth]{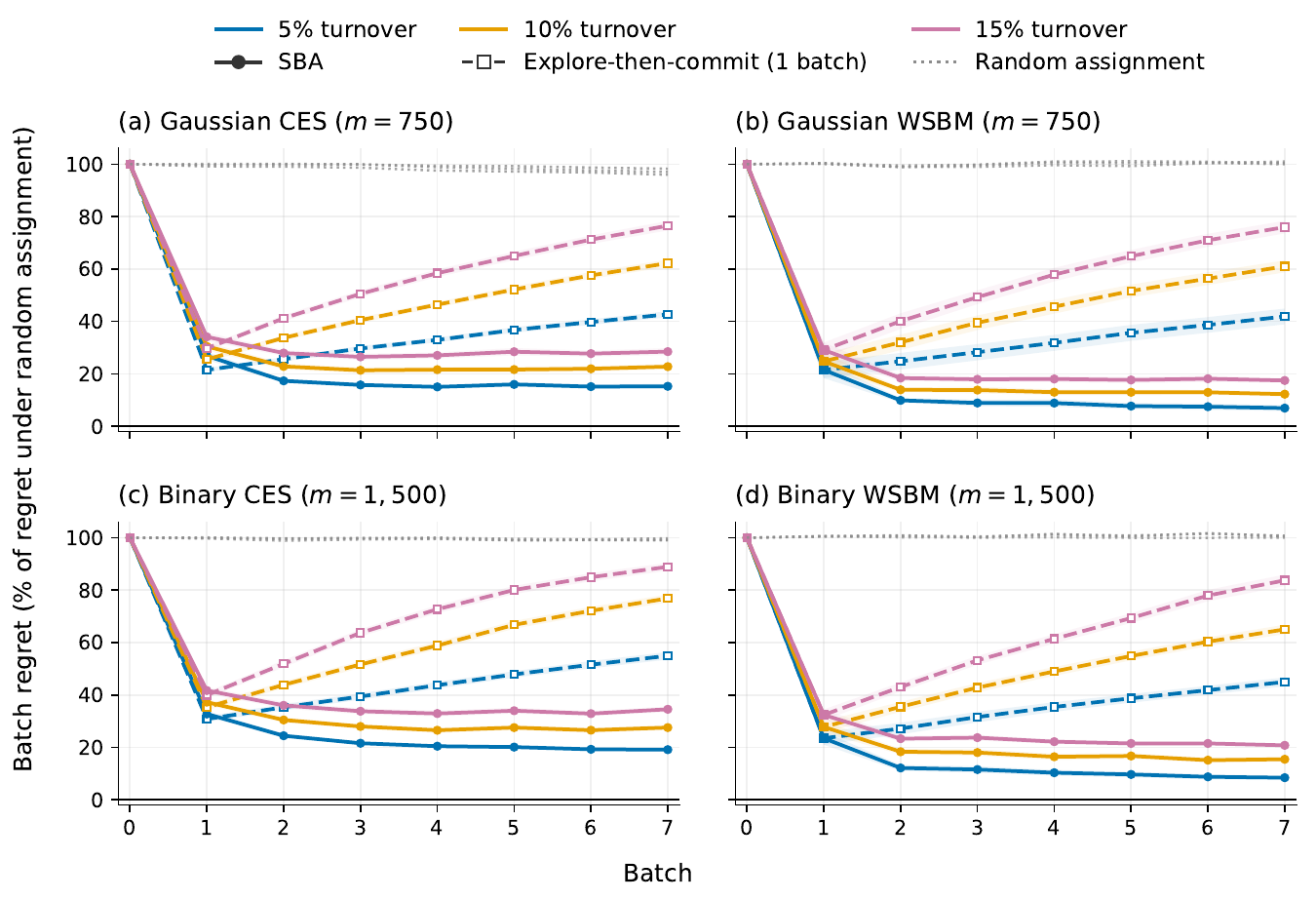}
    \caption{Batch
    regret under individual turnover, for the CES DGPs (left) and the WSBM
    DGPs (right) with continuous outcomes (top) and binary outcomes
    (bottom).
    Solid lines show SBA, dashed lines show explore-then-commit
    with one exploratory batch, and dotted lines show random assignment.
    Curves show $P_t$, mean batch regret as a percentage of regret under random assignment;
    shaded bands indicate pointwise $95\%$ Monte Carlo confidence intervals.}
    \label{fig:simulation_turnover}
\end{figure}

Figure~\ref{fig:simulation_turnover} shows that SBA
retains most of its gains as the pool changes.
By batch seven, it removes $81\%$--$93\%$ of the regret of random assignment
with $5\%$ turnover per batch and $65\%$--$83\%$
with $15\%$, compared with $90\%$--$99\%$ without turnover
(Section~\ref{subsec:simulation_specification}).
Regret rises with turnover because newcomers must be assigned before any of
their outcomes are observed.

From Figure~\ref{fig:simulation_turnover}, we also see what a planner
loses by estimating only once.
The regret of explore-then-commit rises after batch one, as the individuals it
learned about are replaced by newcomers it never learns about.
With $15\%$ turnover, about two-thirds of the pool has been replaced by batch
seven.
SBA learns about newcomers from their first outcomes.
From batch two on, its regret is lower in every design at every turnover rate,
and the batch-seven gap widens from $27$--$37$ percentage points with $5\%$
turnover to $48$--$63$ points with $15\%$.
The faster the pool changes, the more a planner gains from continuing to learn.

\section{Evaluation in LLM-Agent Environments} \label{sec:ai_agents}

The simulations in Section~\ref{sec:numerical} evaluate SBA under DGPs that we
specify.
We now evaluate it in environments where the DGP is unknown, so the functional
form and complexity of the outcome surface are not known in advance.
Field experiments would provide such environments, but deploying alternative
policies repeatedly is costly, and outcomes are never observed for pairs that
are not formed, so regret cannot be measured.
We propose evaluating assignment policies in environments constructed from
conversations between LLM agents.
Each agent is conditioned on a survey-based persona, and pairs of agents
negotiate or make decisions through dialogue, so pair outcomes arise from their
interaction and not from a model we specify.
Because we record the outcomes of every candidate pair before evaluating any
policy, the oracle and regret can be computed exactly.

\subsection{Environment and Design}

Each LLM agent is conditioned on one of 100 survey-based personas from
Twin-2K-500 \citep{toubia2025twin}, and all agents use the same language model.
The personas provide a source of heterogeneity, but neither their profiles nor
the separately elicited preferences are supplied to the planner.
Agents interact in two stylized tasks.
The first task concerns reconciling different priorities, as when collaborators
or online partners agree on the order of a project's objectives.
In joint ranking, which adapts the classic consensus-ranking task
\citep{hall1970effects}, two agents negotiate a shared ranking of six life
priorities.
Each agent's own ranking is elicited separately beforehand.
The outcome is the mean of the two Spearman correlations between the joint
ranking and the agents' own rankings, a continuous measure of agreement.
The second task concerns cooperation when an individual can benefit from the
other's contribution without contributing itself, as when team members choose
whether to exert effort that benefits both.
In the prisoner's dilemma (PD) game, a standard design with pre-play
communication \citep{sally1995conversation,balliet2010communication}, two
agents exchange non-binding messages and then privately decide whether to
contribute their endowments to a joint project.
The outcome equals one when both contribute and zero otherwise, a binary
measure of mutual cooperation.
As in Section~\ref{sec:numerical}, each of the 100 replications begins with
batch zero under random assignment, followed by seven adaptive batches.
Each batch contains $m=500$ interactions, with 9--11 per agent.
We run CES--SBA and WSBM--SBA, the latter with BMA as in
Section~\ref{subsec:model_averaging}, and the
benchmark policies of Section~\ref{subsec:simulation_benchmarks}.
Section~\ref{sec:numerical} reports regret relative to random assignment.
Here we report regret as a percentage of the oracle's expected total outcome:
the share of attainable agreement or cooperation that a policy forgoes.
Random assignment forgoes $21.7\%$ in joint ranking and $38.4\%$ in the PD
game.
Appendix~\ref{app:llm_design} describes the dialogue protocols, the separate
preference elicitations, the outcome construction, and the evaluation
protocol.

\begin{figure}[!tb]
    \centering
    \captionsetup{font=small}
    \includegraphics[width=0.98\linewidth]{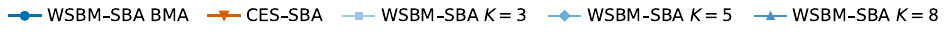}\par
    \vspace{0.3em}
    \begin{minipage}[t]{0.488\linewidth}
        \centering
        \includegraphics[width=\linewidth]{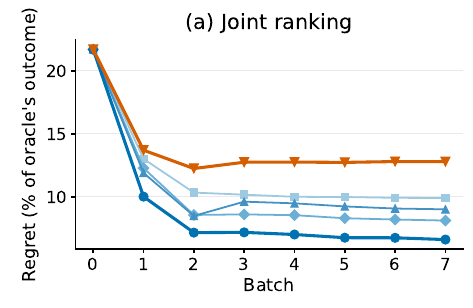}\par
        \vspace{0.3em}
        \includegraphics[width=\linewidth]{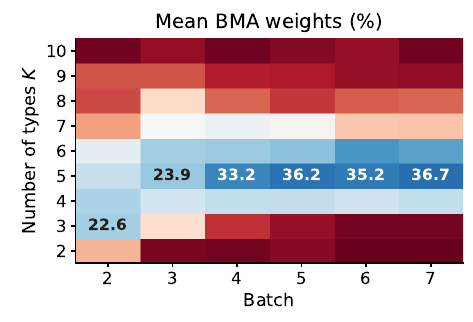}
    \end{minipage}\hfill
    \begin{minipage}[t]{0.488\linewidth}
        \centering
        \includegraphics[width=\linewidth]{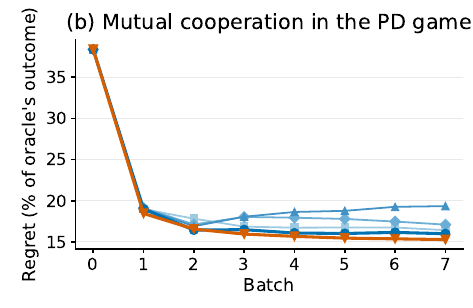}\par
        \vspace{0.3em}
        \includegraphics[width=\linewidth]{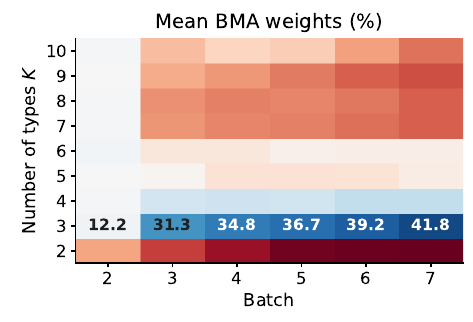}
    \end{minipage}\par
    \vspace{0.3em}
    \includegraphics[width=0.58\linewidth]{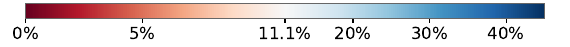}\par
    \caption{Batch regret and BMA weights in the two LLM-agent environments.
    The top panels show mean batch regret as a percentage of the oracle's
    expected outcome across 100 replications. The bottom panels show the mean
    BMA weights used to assign each batch. The heatmaps omit batch one,
    when all weights equal $1/9$. Blue indicates weights above $1/9$ and red
    indicates weights below $1/9$. Labels mark the largest mean weight in each batch.}
    \label{fig:empirical_learning}
\end{figure}

\begin{figure}[!tb]
    \centering
    \captionsetup{font=small}
    \includegraphics[width=0.85\linewidth]{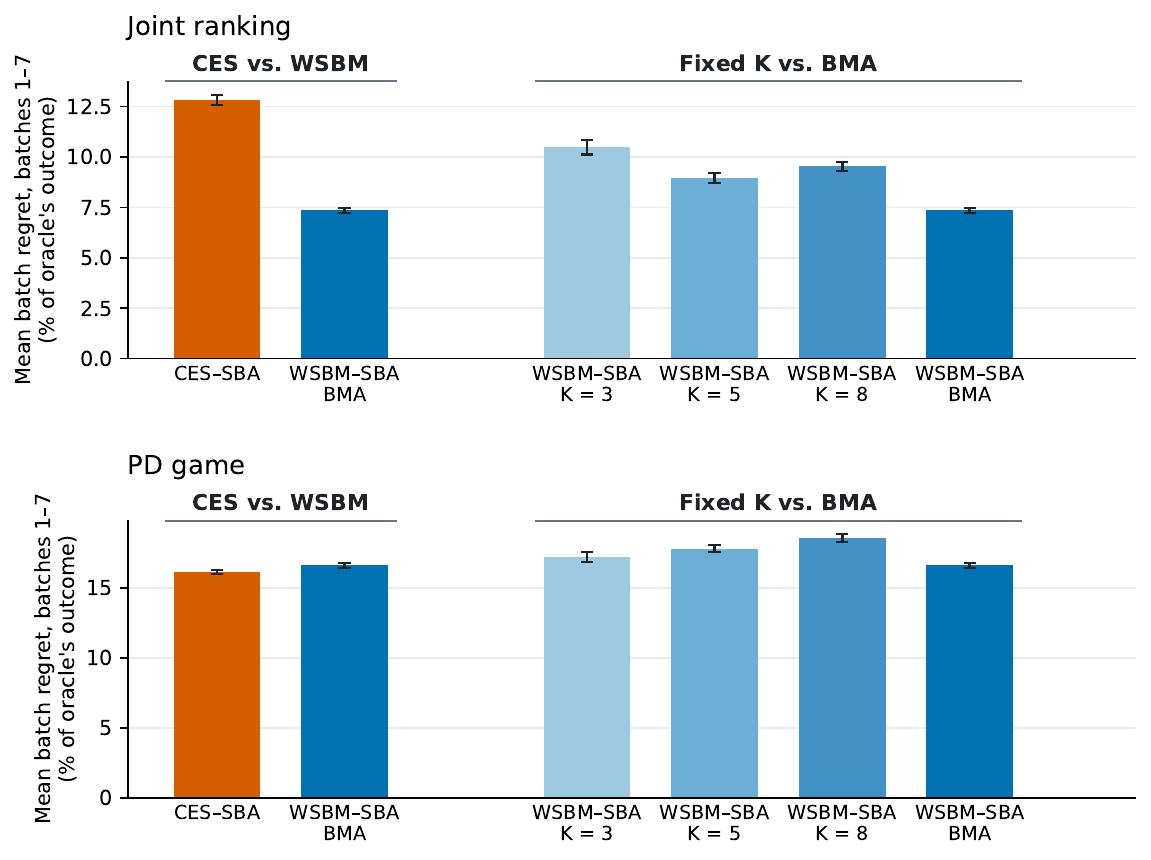}
    \caption{Average regret in the LLM-agent environments: mean batch regret over the adaptive batches one through seven as a percentage of the oracle's expected outcome in one batch, averaged over 100 replications. The left group compares WSBM--SBA with BMA to CES--SBA. The right group compares it to WSBM--SBA with fixed $K$. Error bars are 95\% confidence intervals for the mean. The text reports paired comparisons.}
    \label{fig:empirical_policy_bars}
\end{figure}

\subsection{Results}

Figure~\ref{fig:empirical_learning} reports batch regret and the BMA
weights in the two tasks, and Figure~\ref{fig:empirical_policy_bars} reports
average regret over the seven adaptive batches.
By batch seven, WSBM--SBA reduces regret from $21.7\%$ to $6.6\%$ of the oracle's
outcome in joint ranking and from $38.4\%$ to $16.0\%$ in the PD game.
Across the seven adaptive batches, WSBM--SBA's average regret is
$5.5$ percentage points lower than CES--SBA's in joint ranking
($\mathrm{SE}=0.1$) but only $0.5$ points higher in the PD game
($\mathrm{SE}=0.1$).
In joint ranking, CES--SBA stops improving after batch two and remains near
$13\%$.
The structure of the two tasks suggests why.
In the PD game, an agent's decision to contribute may depend mainly on its own
disposition, so agents can be ordered by their propensity to cooperate, as CES
assumes.
In joint ranking, the value of a partner depends on how well the two agents'
priorities can be reconciled, which WSBM's type-pair means can capture and a
common ordering cannot.

The conclusions of Section~\ref{subsec:simulation_benchmarks} hold in both
tasks (Table~\ref{tab:empirical_benchmarks_full} in
Appendix~\ref{app:benchmarks}).
Under either specification, SBA has lower average regret than
explore-then-commit with the same specification, for every number of
exploratory batches, and than the unstructured bandit.
WSBM--SBA, for example, forgoes $7.3\%$ of the oracle's outcome in joint
ranking and $16.6\%$ in the PD game, against $9.6\%$ and $19.0\%$ for the best
explore-then-commit WSBM policy.
Both specifications also have lower regret than every heuristic rule in
both tasks.
In joint ranking, however, CES--SBA improves on the best heuristic by
$0.7$ percentage points, compared with $6.2$ points for WSBM--SBA.

To assess the value of BMA, we also run WSBM--SBA with $K$ fixed at 3, 5, and
8.
As in Section~\ref{subsec:simulation_bma}, BMA
outperforms the best fixed
choice of $K$ in each task. It reduces average regret by $1.6$ percentage
points ($\mathrm{SE}=0.1$) relative to $K=5$ in joint ranking and by
$0.6$ points ($\mathrm{SE}=0.2$) relative to $K=3$ in the PD game.
By batch seven, it places $66\%$ of its weight on $K=5$ and $K=6$ in joint
ranking and $61\%$ on $K=3$ and $K=4$ in the PD game.
These weights measure predictive support within the candidate set, not a true
number of types.

The three findings of Section~\ref{sec:numerical} therefore hold when the DGP
is unknown.
SBA outperforms the benchmark policies under either specification.
The parametric specification is less robust: CES--SBA has slightly lower regret than
WSBM--SBA in the PD game, but in joint ranking its regret is more than five percentage
points higher.
BMA removes the need to fix the number of types in advance and performs better than the best fixed value.

\section{Conclusion}
\label{sec:conclusion}

This paper develops Sequential Bayesian Assignment (SBA), a batched
structured-bandit algorithm for adaptive network formation.
SBA learns individual characteristics and the production relationship from
pair outcomes alone and uses them to form each new network.
Its structure comes from a network production model, for which we consider two
specifications: a parametric CES model and a flexible WSBM with latent types.
We also develop two extensions of SBA.
Reference-batch updating keeps estimation stable as assignments concentrate on
a few high-outcome pairs, and Bayesian model averaging removes the need to fix
WSBM's number of latent types in advance.

The paper also provides an asymptotic foundation for learning under adaptive
assignment.
We show that learning across adaptively chosen batches can be represented by a
sequential Gaussian experiment, even though each assignment depends on earlier
outcomes.
In this experiment, SBA's precision-weighted update is the Bayesian update.
Sequential updating therefore captures, asymptotically, all the information
that the observed outcomes carry about the production parameters, and regret
per interaction vanishes as the batch size grows.

SBA also performs well in finite samples.
In Monte Carlo simulations and in LLM-agent environments, where the
data-generating process is unknown, it reduces regret substantially within a
few batches and outperforms explore-then-commit policies, an unstructured
bandit, and heuristic rules.
The WSBM specification is more robust to misspecification.
Where WSBM is misspecified in the simulations, WSBM--SBA stays within three
percentage points of CES--SBA.
Where CES is misspecified, CES--SBA leaves about half of the regret of random
assignment by batch seven, and WSBM--SBA less than $2\%$.
The LLM-agent environments show the same pattern.

These results offer guidance to a planner.
For a planner who knows little about how individual characteristics combine,
the flexible WSBM specification is a low-risk choice, because the cost of
misspecification is asymmetric.
The planner also need not choose WSBM's number of latent types in advance.
Bayesian model averaging achieves lower average regret than every fixed number
we tested.
The planner should also continue to learn instead of estimating the model
once, especially when the pool changes.
A policy that estimates the model only once never learns about newcomers, and
in our simulations SBA's advantage over such a policy grows with turnover.

Our analysis leaves several questions for future research.
First, we take the batch size as given.
This matches many applications, in which firms and platforms plan on a fixed
cycle, such as a month or a quarter.
It would be valuable to study how a planner who can choose the batch size
should do so, and how regret evolves as batches accumulate.
Second, the model assumes that the planner chooses every pair, that each
interaction involves two individuals, and that individual characteristics do
not change with experience.
Relaxing these assumptions would extend SBA to settings in which individuals
choose their own partners, work in larger teams, or improve with experience.

\clearpage
\begin{center}
{\Large\bfseries Appendix}
\end{center}

\appendix
\counterwithin{table}{section}
\counterwithin{figure}{section}
\counterwithin{equation}{section}
\counterwithin{assumption}{section}
\counterwithin{proposition}{section}
\counterwithin{corollary}{section}
\counterwithin{theorem}{section}
\section[Asymptotic Foundations for Sequential Learning and Adaptive Network Formation]{Asymptotic Foundations for Sequential Learning\\and Adaptive Network Formation}
\label{app:asymptotic_representation}

\begingroup
Fix $T$ and let $\m\to\infty$, scaling the bounds in
\eqref{eqn:pairing_constraints} as needed for feasibility. Write $\lpintb=\sqrt{\m}(\pintb-\pintb_0)$
and $\mathcal H_t=\sigma(\filtr_{t-1},\mathcal A_t,\vZ)$ under WSBM,
with $K$ fixed and correctly specified. Under CES, the pool is fixed and
$\pintb=\cespb$ includes the individual fixed effects, so
$\mathcal H_t=\sigma(\filtr_{t-1},\mathcal A_t)$.

\subsection*{Batched LAN and the Limit Experiment}

\begin{assumption}[Within-batch LAN]
\label{assm:lan}
For each batch $t$ there are a score $\CSb_t$, a function of the batch's
outcomes and $\mathcal H_t$, and a bounded, $\mathcal H_t$-measurable
information matrix $\QV_t$ such that, for every fixed $\lpintb$ and under
$\pintb_0$,
\[
\log\frac{dP_{\pintb_0+\lpintb/\sqrt{\m}}}{dP_{\pintb_0}}
(\mathcal{D}_t\mid\mathcal H_t)
=\lpintb^\trans\CSb_t-\tfrac12\lpintb^\trans\QV_t\lpintb+\op(1).
\]
Moreover, conditional on $\mathcal H_t$, we have
$\CSb_t\wto\mathcal N(\mfzero,\QV_t)$.
\end{assumption}
Conditioning on $\mathcal H_t$ lets information vary with the network.
Conditional convergence means pointwise convergence in probability of the
conditional characteristic functions.
Under CES, applying the LAN expansion of
\citet[Theorem~7.2]{van2000asymptotic} to each ordered pair and summing
gives Assumption~\ref{assm:lan} with batch Fisher information $\m\QV_t$.
Under WSBM, we follow \citet[Proposition~1]{zhouxu2026variational}
and condition on $\mathcal H_t$. For outcome families differentiable in
quadratic mean, as in \eqref{eqn:outcome_families}, this gives
\[
\CSb_t=\frac{1}{\sqrt{\m}}\sum_{j=1}^{\m}\score_{j,t},
\qquad
\QV_t=\mathrm{diag}\left(\frac{\m_{ab,t}}{\m}\FI(a,b)\right)_{a,b},
\]
where $\score_{j,t}$ is the score vector of interaction $j$ at
$\pintb_0$, $\m_{ab,t}/\m$ is the interaction share of type pair $(a,b)$
(pooling both orders for interchangeable roles), and $\FI(a,b)$ is its
Fisher information per interaction. If a type pair's share is zero or tends
to zero, its normalized score and local log-likelihood ratio are both
$\op(1)$ by quadratic mean differentiability.

\Needspace{2\baselineskip}
The outcome families in \eqref{eqn:outcome_families} satisfy
Assumption~1 of \citet{zhouxu2026variational}, with the Gaussian variance
held fixed. Under our model, network exogeneity (Assumption~2(a)) holds
given $\mathcal H_t$ because SBA assigns pairs before observing their outcomes.
As discussed after their Assumption~2(b), \emph{coverage} requires all
type-pair shares to be bounded away from zero with high probability.
We assume degree growth and separation (Assumption~3). As
$\n\to\infty$, $\m/(\n\log\n)\to\infty$ and, with high probability, any
labeling with $s$ errors after optimal relabeling loses at least $cs\m/\n$
in expected log likelihood even after refitting, for some $c>0$. We assume
positive population type shares and
consistent label alignment. For this analysis, we restrict the type-pair
parameters to a fixed compact interval with the true values in its interior.
Coverage helps us estimate how well each type pair performs, while
separation helps us infer which individuals belong to each type.
The matching constraints in \eqref{eqn:pairing_constraints}
guarantee neither coverage nor separation because distinct partners
may all be of the same type. Under reference-batch updating
(Section~\ref{subsec:reference_updating}), the exploratory batch supplies
half the pooled observations. If it satisfies both conditions, so does
the pooled design.

Conditional on $\mathcal H_t$, the next lemma follows from Theorem~2(ii)
and Proposition~2 of \citet{zhouxu2026variational}, applied along
subsequences with positive limiting type-pair shares.
By compactness, every sequence of designs satisfying the coverage
and separation bounds has such a subsequence.

\begin{lemma}[Equivalence of variational estimation to MLE]
\label{lem:variational}
Under $\pintb_0$, consider a WSBM batch with coverage.
\begin{itemize}
\item[(i)] If the total ELBO is within $\kappa_\n=\op(1)$ of its global
maximum, the aligned estimate satisfies
$\sqrt{\m}(\widehat{\pintb}_t-\pintb_0)=\QV_t^{-1}\CSb_t+\op(1)$, as does the
maximum likelihood estimate computed with the types observed.
\item[(ii)] If $\kappa_\n=0$, then for some $c>0$,
$1-\prod_{i=1}^{\n}\widehat q_{i,t}(\Z_i)=O_{\mathrm P}(e^{-c\m/\n})$, so
$\max_i\{1-\widehat q_{i,t}(\Z_i)\}=\op(\m^{-k})$ for every $k$.
\end{itemize}
\end{lemma}

A policy is \emph{convergent} if $(\QV_t,\CSb_t)_{t=0}^T\wto
(\bar\QV_t,\bar{\CSb}_t)_{t=0}^T$ under $\pintb_0$. For such a policy,
the joint distribution of scores and information stabilizes as batch size
grows. The planner may still change assignments from one batch to the next.
Bounded information and Assumption~\ref{assm:lan} imply tightness, so
every policy has convergent subsequences. The regret bound in
Proposition~\ref{prop:regret_band}(ii) holds along all such subsequences,
even when their limits differ.
Write $P_{\pintb}^{(T)}$ for the law of $\filtr_T$ under CES and
of $(\filtr_T,\vZ)$ under WSBM, with $\pzb$ held fixed.

\Needspace{4\baselineskip}
\begin{proposition}[Batched LAN and limit experiment]
\label{prop:gaussian_representation}
Suppose Assumption~\ref{assm:lan} holds.
\begin{itemize}
\item[(i)] For every policy and every $\lpintb$, under $\pintb_0$,
\[
\log\frac{dP^{(T)}_{\pintb_0+\lpintb/\sqrt{\m}}}{dP^{(T)}_{\pintb_0}}
=\sum_{t=0}^{T}\Big(\lpintb^\trans\CSb_t-\tfrac12\lpintb^\trans\QV_t\lpintb\Big)
+\op(1).
\]
\item[(ii)] For a convergent policy, the scores and information matrices
also converge jointly under every local alternative
$\pintb_0+\lpintb/\sqrt{\m}$, with
\[
\bar{\CSb}_t\mid(\bar\QV_0,\bar{\CSb}_0,\dots,\bar{\CSb}_{t-1},\bar\QV_t)
\sim\mathcal N(\bar\QV_t\lpintb,\bar\QV_t),
\]
and the conditional law of $\bar\QV_t$ given the earlier stages does not
depend on $\lpintb$.
\item[(iii)] For a convergent WSBM policy, suppose batch $t$ meets the coverage
and ELBO conditions of Lemma~\ref{lem:variational}(i). Then
$\sqrt{\m}(\widehat{\pintb}_t-\pintb_0)\wto\bar\QV_t^{-1}\bar{\CSb}_t$
jointly with (ii). If Lemma~\ref{lem:variational}(ii) holds through $t$,
a uniform prior in~\eqref{eqn:q_update} gives
$\max_i\{1-\tilde q_{i,t}(\Z_i)\}=O_{\mathrm P}(e^{-c\m/\n})$ for some $c>0$.
\end{itemize}
\end{proposition}

To illustrate part (ii), suppose a manager gives more work to teams with
strong sales. If this doubles next month's assignments to type pair
$(a,b)$, it also doubles that month's information about $\pint_{ab}$
under WSBM. The decision is \emph{adapted} because it uses only
information available at the time. By the argument of
\citet[Theorem~2]{hirano2023asymptotic}, adapted statistics converging
jointly with the scores and information under $\pintb_0$ admit a common
representation across local alternatives.

\begin{proof}
(i) In the history likelihood (conditional on types under WSBM), the
parameter-independent assignment probabilities cancel in the ratio. Sum
Assumption~\ref{assm:lan} over batches.
The cumulative information may remain random in the limit.

(ii) For any bounded continuous $g$ of $(\QV_u,\CSb_u)_{u<t}$ and
$\QV_t$, conditioning on $\mathcal H_t$ gives
$\Exp[g(e^{\mathrm i v^\trans\CSb_t}-e^{-v^\trans\QV_t v/2})]\to0$.
The joint limit thus gives (ii) at $\lpintb=\mfzero$. In (i), each
limiting likelihood factor has mean one given the past and $\bar\QV_t$,
so their product has mean one. Le Cam's lemmas
\citep[Chapter~6]{van2000asymptotic} give contiguity and tilt the joint law by
this product. Future factors integrate to one. The stage-$t$ factor leaves
the conditional law of $\bar\QV_t$ unchanged and shifts the conditional score
mean to $\bar\QV_t\lpintb$.
Including past adapted statistics in $g$ gives the same tilt for
the joint limit. Only the conditional score laws change, so the same
randomized decision rules apply for every $\lpintb$.

(iii) Apply Lemma~\ref{lem:variational}(i), contiguity, and
Slutsky's lemma. For maximum accumulated and batch membership errors $e_t$ and $d_t$,
\eqref{eqn:q_update} gives $e_0=d_0$ and
$e_t\le e_{t-1}d_t/[(1-e_{t-1})(1-d_t)]$.
Since $d_t\leq 1-\prod_i\widehat q_{i,t}(\Z_i)$, the rate follows by
induction from Lemma~\ref{lem:variational}(ii).
\end{proof}
\par\endgroup

\subsection*{Sequential Belief Updating and Regret}

\begingroup
In the Gaussian limit, the planner needs only two running totals to
update beliefs about $\lpintb$. The cumulative score indicates which small
changes in the parameters the outcomes favor, and the cumulative
information matrix measures how precisely the data distinguish among them.

\begin{corollary}[Sequential updating and full-history re-estimation]
\label{cor:exact_update}
Under Assumption~\ref{assm:lan}, use subscript $0{:}t$ for sums
over batches $0$ through $t$.
\begin{itemize}
\item[(i)] Under every policy in the limit experiment,
$(\bar{\CSb}_{0:t},\bar\QV_{0:t})$ is sufficient for $\lpintb$.
\item[(ii)] Under WSBM, suppose Lemma~\ref{lem:variational}(i) holds through
$t$ and the pooled ELBO gap is $\op(1)$. On the same history, SBA's
belief mean and the pooled estimate satisfy
\[
\sqrt{\m}(\widetilde{\pintb}_t-\pintb_0)
=\QV_{0:t}^{-1}\CSb_{0:t}+\op(1)
=\sqrt{\m}(\widehat{\pintb}_{0:t}-\pintb_0)+\op(1).
\]
For convergent policies, both sides converge to
$\bar\QV_{0:t}^{-1}\bar{\CSb}_{0:t}$. In the limit experiment, a common prior
and assignment rule give identical beliefs and assignment probabilities.
\end{itemize}
\end{corollary}

\begin{proof}
(i) Proposition~\ref{prop:gaussian_representation} gives the
log-likelihood ratio $\lpintb^\trans\bar{\CSb}_{0:t}
-\tfrac12\lpintb^\trans\bar\QV_{0:t}\lpintb$, proving (i). For a Gaussian
prior, posterior precision and mean satisfy
\begin{equation}
\boldsymbol{P}_t=\boldsymbol{P}_{-1}+\bar\QV_{0:t},
\qquad
\boldsymbol{P}_t\boldsymbol{m}_t
=\boldsymbol{P}_{-1}\boldsymbol{m}_{-1}+\bar{\CSb}_{0:t},
\label{eqn:gaussian_cumulative_state}
\end{equation}
whether updated sequentially or all at once.

(ii) By Lemma~\ref{lem:variational}(i), weighting each batch estimate
by its estimated precision $\m\QV_u+\op(\m)$ gives the first equality.
A prior of fixed precision is asymptotically negligible.
For the second equality, apply \citet[Lemma~A.4]{zhouxu2026variational}
given each $\mathcal H_u$ and take a union bound over batches.
With high probability, every labeling with $s$ errors loses at least
$cs\m/\n$ in each batch's maximized log likelihood. This argument never
conditions on future assignments.

Imposing common type-pair parameters can only lower the sum of the
separate maxima. At $\vZ$ the loss is $O_{\mathrm P}(1)$ even at
$\pintb_0$ \citep[Lemma~A.2(a)]{zhouxu2026variational}. Counting the
profiled type-share term once changes the contrast by $O(s)$ since
population shares are positive. Thus separation survives pooling, and the
mean-field argument of \citet[Theorem~2(ii)]{zhouxu2026variational} puts the
aligned fit within $\op(1)$ of the observed-type maximum. Their Lemma~A.2(a)
localizes it at rate $\sqrt{\m}$ since gains in other batches are
$O_{\mathrm P}(1)$. Maximizing the sum of the locally uniform quadratic
expansions in their Lemma~A.1(a) gives the second equality.
\end{proof}
\par\endgroup

\begingroup
For $t<T$, let $\boldsymbol x_{t+1}$ maximize $\sum_e x_e\widetilde\lvl_{e,t}$
over $\mathcal X$ using predicted pair means $\widetilde\lvl_{e,t}$.
For each true mean $\lvl_e(\pintb)$, define
$s_{e,t}^2=\nabla\lvl_e^\trans(\m\QV_{0:t})^{-1}\nabla\lvl_e$
at $\pintb_0$. Let $C$ count type pairs under WSBM and individual pairs
under CES. The number of CES parameters $d=\dim(\cespb)$ is $\n+1$
when roles are interchangeable and $\n+2$ otherwise.

\Needspace{4\baselineskip}
\begin{proposition}[Regret bound]\label{prop:regret_band}
\begin{itemize}
\item[(i)] Next-batch regret satisfies $\mathrm{regret}_{t+1}
\leq2\m\max_e|\widetilde\lvl_{e,t}-\lvl_e|$.
\item[(ii)] Suppose Assumption~\ref{assm:lan} holds, $\QV_0$ converges in
probability to a nonsingular matrix, the $C$ distinct pair means are
continuously differentiable near $\pintb_0$, and
\[
\sqrt{\m}(\widetilde{\pintb}_t-\pintb_0)=\QV_{0:t}^{-1}\CSb_{0:t}+\op(1),
\qquad
\max_e\bigl|\widetilde\lvl_{e,t}-\lvl_e(\widetilde{\pintb}_t)\bigr|
=\op(\m^{-1/2}).
\]
For $\alpha\in(0,1)$, let $z_\alpha$ solve
$C\Pr(\chi^2_{t+1}>z_\alpha^2)=\alpha$ under WSBM and
$\Pr(\chi^2_{d(t+1)}>z_\alpha^2)=\alpha$ under CES.
Then, under $\pintb_0$ and every local alternative
$\pintb_0+\lpintb/\sqrt{\m}$,
\[
\liminf_{\m\to\infty}\Pr\Bigl(
\mathrm{regret}_{t+1}\leq2z_\alpha\,\m\max_e s_{e,t}\Bigr)
\geq1-\alpha,
\]
and the same bound holds with $s_{e,t}$ replaced by estimates whose ratio
to $s_{e,t}$ converges to one in probability, uniformly over pairs.
\end{itemize}
\end{proposition}
\begin{proof}
(i) By optimality,
$\sum_e(x^\star_e-x_{t+1,e})\widetilde\lvl_{e,t}\le0$. Subtract this
quantity from regret and use $\sum_e|x^\star_e-x_{t+1,e}|\le2\m$.
(ii) Along any convergent subsequence, write the centered Gaussian scores
as $\bar\QV_u^{1/2}\xi_u$ for independent standard Gaussian vectors
$\xi_u$ (Proposition~\ref{prop:gaussian_representation}). Contiguity and
the delta method give the limiting standardized prediction error
\[
\frac{a_e^\trans\sum_{u=0}^t\bar\QV_u^{1/2}\xi_u}
     {(a_e^\trans\bar\QV_{0:t}a_e)^{1/2}},
\qquad a_e=\bar\QV_{0:t}^{-1}\nabla\lvl_e .
\]
The squared weights sum to one. By Cauchy--Schwarz, the squared
error is bounded by the sum of squares of the contributing coordinates.
Under WSBM, each type pair uses one coordinate per batch, so take a union
bound over $C$ variables with $\chi^2_{t+1}$ laws. Under CES,
$\sum_{u=0}^t\|\xi_u\|^2\sim\chi^2_{d(t+1)}$ bounds all pairs.
Apply (i) at critical values increasing to $z_\alpha$. Slutsky's lemma
covers estimated standard errors.
\end{proof}

The bound in part (i) can be conservative. If the planner overestimates
each pair's mean by $\varepsilon>0$, the predicted total for every
feasible network is too high by $\m\varepsilon$. The ranking is
unchanged, so regret is zero even though the bound is $2\m\varepsilon$.
For fixed $T$, part (ii) implies that regret per interaction is
$O_{\mathrm P}(\m^{-1/2})$.
For linearized means under \eqref{eqn:gaussian_cumulative_state}, the
Gaussian maximum inequality bounds posterior expected regret of the
posterior-mean assignment by $\m\sqrt{2\log C}$ times the largest posterior
standard deviation of a pair mean.
\par\endgroup

\section{Design of the LLM-Agent Experiments} \label{app:llm_design}

This appendix documents the two environments used in
Section~\ref{sec:ai_agents}.
We describe the common protocol and policy evaluation procedure
(Appendix~\ref{app:llm_protocol}), the tasks and their outcome measures
(Appendix~\ref{app:llm_tasks}), and checks on the environment
(Appendix~\ref{app:llm_checks}).

\subsection{Common Protocol} \label{app:llm_protocol}

All agents are driven by the same language model, \texttt{gpt-4.1-mini}.
Each agent is conditioned on one of 100 personas from Twin-2K-500
\citep{toubia2025twin}, whose survey-based profiles describe a person's values,
circumstances, and temperament.
The prompts use summaries of these profiles.
The same personas take part in both tasks.
The following design choices govern how meetings are generated and used to
evaluate network formation policies.

\paragraph{No injected behavioral targets.}
The dialogue prompt contains only the persona profile and the task rules.
Each persona's own ranking in joint ranking is elicited separately and withheld from both agents during their interactions.
The rankings are used to score joint-ranking outcomes.
The planner never observes them.
This separation allows us to measure behavior without instructing agents to
reproduce the separately elicited responses.

\paragraph{Two-phase meetings.}
Each meeting begins with free-form turns, in which the agents discuss and
negotiate without format constraints.
It ends with structured turns that produce a ranking or a sealed contribution
decision in a machine-readable format.
The outcome is then computed by a fixed scoring rule.
Each meeting starts with a fresh dialogue history.

\paragraph{Sampling temperature.}
We use stochastic generation to allow repeated meetings of the same pair to
produce different outcomes, consistent with the use of language models to
simulate heterogeneous responses \citep{argyle2023out}.
Free-form dialogue uses temperature 0.7.
Joint ranking's structured proposal, response, and final-ranking turns use
temperature 0.3.
PD contribution decisions determine the behavioral outcome and remain at 0.7.

\paragraph{Repeated meetings and replay.}
Each pair meets ten times in each task.
The two agents alternate dialogue roles across repetitions, giving each agent
five meetings in each role.
This balances role exposure rather than assuming that role effects are absent.
When a policy assigns a pair, its observed outcome is drawn uniformly, with
replacement, from the pair's ten recorded outcomes.
The resulting empirical distribution remains fixed throughout policy
evaluation.

Let $Y_{ii'r}$ denote the recorded outcome of meeting $r$ for pair $(i,i')$.
Its expected outcome in the replay environment is
$\lvl_{ii'}^{\mathrm{pool}}=\frac{1}{10}\sum_{r=1}^{10}Y_{ii'r}$.
Because all pair means are available, the expected total
outcome of any feasible network and the corresponding oracle can be computed
directly.
The planner receives only the outcomes drawn for its selected pairs.
Exact regret therefore refers to this empirical environment.
The pool means remain finite-sample estimates of expected outcomes under newly
generated agent interactions.

\paragraph{Policy evaluation.}
Each of the 100 replications begins with batch zero under random assignment and
continues with seven adaptive batches.
Every batch contains 500 interactions and satisfies the constraints in
Equation~\eqref{eqn:pairing_constraints}, with 9--11 interactions per agent and
no pair meeting twice, and the oracle faces the same constraints.
Within each replication, all policies share batch zero and form networks by the
same assignment rule, so comparisons across policies are paired by replication.
Outcomes are modeled as Gaussian in joint ranking and as Bernoulli in the PD
game.
Unless $K$ is fixed, WSBM policies average over $K=2,\ldots,10$ as in
Section~\ref{subsec:model_averaging}, starting from uniform weights and with
$\alpha^{\mathrm{BMA}}=\n/2$.

\subsection{Tasks and Outcome Measures} \label{app:llm_tasks}

Table~\ref{tab:llm_tasks} summarizes the two tasks.
Each is a stylized version of a common situation: reconciling different
priorities, and cooperating when free-riding is tempting.
The tasks provide a continuous ranking-agreement measure and a binary
cooperation measure, respectively.

\begin{table}[!htbp]
    \centering
    \captionsetup{font=small}
    \caption{Design of the two LLM-agent tasks.}
    \label{tab:llm_tasks}
    \small
    \begin{tabular}{>{\raggedright\arraybackslash}p{2.9cm} >{\raggedright\arraybackslash}p{5.8cm} >{\raggedright\arraybackslash}p{5.8cm}}
    \toprule
     & Joint ranking & PD game \\
    \midrule
    Task & Negotiate one shared ranking of six life priorities & Decide privately whether to contribute a \$10 endowment to a joint project \\[3pt]
    Free-form phase & Four discussion turns & Three non-binding messages \\[3pt]
    Structured phase & Proposal, response, and final version, recorded as rankings & Simultaneous sealed decisions \\[3pt]
    Elicited separately & Each agent's own ranking, the median of three elicitations, used only for scoring & None \\[3pt]
    Outcome & $Y=\tfrac12(r_1+r_2)\in[-1,1]$ & $Y=\mathbf{1}\{\text{both contribute}\}$ \\[3pt]
    Outcome model & Gaussian & Bernoulli \\[3pt]
    Pool summary & Mean 0.676, median 0.714 & Mutual cooperation in 44.8\% of meetings \\[3pt]
    Source paradigm & Group consensus ranking \citep{hall1970effects}; Rokeach values \citep{rokeach1973nature} & Prisoner's dilemma with pre-play communication \citep{sally1995conversation,balliet2010communication} \\[3pt]
    \bottomrule
    \end{tabular}
\end{table}

\paragraph{Joint ranking.}
The six items are career achievement and recognition, financial security,
helping others and community service, personal creativity and self-expression,
tradition and stability, and learning and intellectual growth.
After the discussion, one agent proposes a ranking, the other confirms it or
returns a modified version, and the first either accepts that version or
restates its own.
If the two final versions differ, as in 64.5\% of meetings, the joint ranking
is their rank average.
The outcome averages $r_1$ and $r_2$, the Spearman correlations between
the joint ranking and each agent's own ranking.
It is high when the agreement respects both agents' priorities and low when one
agent gives up its top priorities.
Classic consensus-ranking tasks score a group's ranking against an expert
answer.
We score it against the participants' own priorities instead.
Each agent's own ranking is elicited outside the dialogue.
The agent ranks the priorities three times, and the three rankings are combined
by median rank.
These rankings are stable: across the three elicitations of the same persona,
the mean pairwise Spearman correlation is 0.97.

\paragraph{PD game.}
Each agent holds \$10.
Contributions are multiplied by 1.5 and split equally, so mutual contribution
pays \$15 each, mutual keeping \$10 each, and a lone contributor receives
\$7.50 while the other receives \$17.50.
These payoffs have the prisoner's-dilemma ordering; equivalently, the game is a
two-player public-goods game with a marginal per-capita return of 0.75 and
all-or-nothing contributions.
The rules use the neutral wording of \citet*{fischbacher2001people}.

\subsection{Checks on the Environment} \label{app:llm_checks}

We report two checks on the evaluation environment.

\paragraph{Precision of pair means.}
The language model generates dialogue stochastically and the two agents
alternate roles, so the same pair can reach different outcomes in repeated
meetings.
The pair means define the oracle and regret, so we check how much of
their variation reflects differences between pairs rather than this
meeting-to-meeting variation.
This share is the reliability $s_b^2/(s_b^2+s_w^2/R)$, where $R$ is the number
of meetings per pair, $s_b$ is the standard deviation of true pair means across
pairs, and $s_w$ is the standard deviation of a single meeting's outcome across
a pair's repeated meetings.
With $R=10$, it is 0.977 in joint ranking ($s_b=0.174$, $s_w=0.084$) and 0.941
in the PD game ($s_b=0.351$, $s_w=0.278$).
A single meeting, which is what a policy observes each time it assigns a pair,
has reliability 0.810 and 0.614.

\paragraph{Rule for unresolved negotiations.}
We check that the pair means do not hinge on the rank-average rule for
unresolved negotiations.
Both final versions are recorded, so we recompute outcomes under three
alternatives: the proposer's final ranking, the responder's, and a fair coin
between them.
The resulting pair means correlate 0.990, 0.992, and 0.996 with those under the
rank-average rule.
Most disagreements are small: in 54.5\% of them, the two versions differ by a
single swap of adjacent items.

\section{Benchmark Policies} \label{app:benchmarks}

This appendix defines the benchmark policies of
Sections~\ref{subsec:simulation_benchmarks} and~\ref{sec:ai_agents} and reports
the results for each of them.
Every policy shares each replication's individual pool, batch zero,
constraints, and oracle with SBA, and forms the network of each adaptive batch
by solving the problem in Equation~\eqref{eqn:pairing_program} with its own
link weights.
Let $s_i$ denote the average outcome of individual $i$'s interactions in all
earlier batches.

\textit{Explore-then-commit.}
The planner uses random assignment for $k\in\{1,2,3\}$ batches, including
batch zero, fits the CES or WSBM specification to the pooled exploratory
data, and uses the resulting assignment in every remaining batch.

\textit{Unstructured bandit.}
Thompson sampling treats every candidate pair as an independent arm, with a
Beta prior centered at the batch-zero success rate for binary outcomes and a
Gaussian posterior on standardized outcomes for continuous outcomes.

\textit{Heuristic rules.}
Pair similar (positive assortative assignment) uses the link weights
$-(s_i-s_{i'})^2$, and pair dissimilar (negative assortative assignment) uses
$(s_i-s_{i'})^2$.
Split-half ranks individuals by $s_i$ and pairs individuals in the top half
with individuals in the bottom half.
Keep good pairs retains the half of the current pairs with the highest average
outcomes so far and replaces the rest with random pairs.
Win-stay, lose-shift retains a pair if its latest outcome exceeds the mean
outcome in batch zero and replaces the other pairs at random.

\begin{table}[!htbp]
    \centering
    \captionsetup{font=small}
    \caption{Average regret of every policy in the four simulation designs.}
    \label{tab:benchmarks_full}
    \small
    \begin{tabular}{lcccc}
    \toprule
     & \multicolumn{2}{c}{Continuous outcomes} & \multicolumn{2}{c}{Binary outcomes} \\
    \cmidrule(lr){2-3}\cmidrule(lr){4-5}
     & CES DGP & WSBM DGP & CES DGP & WSBM DGP \\
    \midrule
    WSBM--SBA & 11.9 (0.4) & 4.9 (0.3) & 15.9 (0.4) & 5.5 (0.3) \\
    Explore-then-commit WSBM, one batch & 18.6 (0.5) & 15.9 (1.6) & 29.5 (0.8) & 20.1 (1.5) \\
    Explore-then-commit WSBM, two batches & 24.2 (0.4) & 16.4 (0.3) & 30.0 (0.4) & 17.1 (0.4) \\
    Explore-then-commit WSBM, three batches & 35.2 (0.2) & 29.0 (0.3) & 38.8 (0.2) & 29.1 (0.3) \\
    \addlinespace
    CES--SBA & 9.9 (0.3) & 54.2 (1.9) & 14.8 (0.3) & 48.0 (1.9) \\
    Explore-then-commit CES, one batch & 16.7 (0.3) & 58.7 (2.1) & 26.7 (0.5) & 52.5 (1.7) \\
    Explore-then-commit CES, two batches & 22.1 (0.1) & 57.3 (1.4) & 26.8 (0.2) & 55.5 (1.0) \\
    Explore-then-commit CES, three batches & 32.9 (0.1) & 61.9 (0.7) & 35.8 (0.1) & 63.0 (0.8) \\
    \addlinespace
    Unstructured bandit & 81.8 (0.1) & 76.3 (0.8) & 83.0 (0.1) & 70.0 (0.6) \\
    \addlinespace
    Pair similar & 21.9 (0.2) & 120.1 (1.7) & 22.5 (0.3) & 116.4 (1.8) \\
    Pair dissimilar & 150.4 (0.1) & 58.3 (0.7) & 150.2 (0.1) & 51.0 (1.1) \\
    Split-half & 126.8 (0.1) & 87.0 (1.4) & 135.6 (0.2) & 85.5 (0.8) \\
    Keep good pairs & 71.9 (0.2) & 57.2 (0.6) & 82.1 (0.1) & 66.9 (0.6) \\
    Win-stay, lose-shift & 75.2 (0.1) & 60.4 (0.6) & 84.2 (0.1) & 69.6 (0.6) \\
    Random assignment & 100 & 100 & 100 & 100 \\
    \bottomrule
    \end{tabular}

    \vspace{4pt}
    \parbox{0.92\linewidth}{\footnotesize \textit{Notes.} Entries are the average of $P_t$ over the seven adaptive batches across $100$ replications, with Monte Carlo standard errors in parentheses. The table uses a set of replications separate from that of Figure~\ref{fig:simulation_sba}. For explore-then-commit, the number of batches is the number of exploratory batches, including batch zero.}
\end{table}

\begin{table}[!htbp]
    \centering
    \captionsetup{font=small}
    \caption{Average regret of every policy in the LLM-agent environments.}
    \label{tab:empirical_benchmarks_full}
    \small
    \begin{tabular}{lcc}
    \toprule
     & Joint ranking & PD game \\
    \midrule
    WSBM--SBA & 7.35 (0.06) & 16.59 (0.09) \\
    Explore-then-commit WSBM, one batch & 10.01 (0.15) & 18.99 (0.16) \\
    Explore-then-commit WSBM, two batches & 9.56 (0.09) & 20.23 (0.13) \\
    Explore-then-commit WSBM, three batches & 10.87 (0.05) & 22.73 (0.10) \\
    WSBM--SBA, $K=3$ & 10.47 (0.18) & 17.18 (0.18) \\
    WSBM--SBA, $K=5$ & 8.94 (0.12) & 17.79 (0.13) \\
    WSBM--SBA, $K=8$ & 9.54 (0.11) & 18.57 (0.14) \\
    \addlinespace
    CES--SBA & 12.82 (0.13) & 16.10 (0.07) \\
    Explore-then-commit CES, one batch & 13.70 (0.19) & 17.96 (0.09) \\
    Explore-then-commit CES, two batches & 13.71 (0.07) & 19.03 (0.06) \\
    Explore-then-commit CES, three batches & 14.88 (0.05) & 21.74 (0.05) \\
    \addlinespace
    Unstructured bandit & 19.05 (0.02) & 32.53 (0.04) \\
    \addlinespace
    Pair similar & 15.70 (0.07) & 20.62 (0.08) \\
    Pair dissimilar & 25.78 (0.04) & 50.82 (0.04) \\
    Split-half & 23.52 (0.04) & 44.55 (0.05) \\
    Keep good pairs & 14.93 (0.03) & 27.03 (0.05) \\
    Win-stay, lose-shift & 13.54 (0.03) & 26.37 (0.05) \\
    Random assignment & 21.70 (0.05) & 38.38 (0.10) \\
    \bottomrule
    \end{tabular}

    \vspace{4pt}
    \parbox{0.92\linewidth}{\footnotesize \textit{Notes.} Entries are average regret over the seven adaptive batches as a percentage of the oracle's expected total outcome, across $100$ replications, with standard errors in parentheses. WSBM policies average over $K=2,\ldots,10$ unless $K$ is stated. For explore-then-commit, the number of batches is the number of exploratory batches, including batch zero.}
\end{table}

\end{document}